\documentclass[10pt,twocolumn,letterpaper]{article}
\usepackage[margin=0.75in,columnsep=0.25in]{geometry}
\ifdefined\pdfminorversion\pdfminorversion=7\fi
\usepackage[utf8]{inputenc}
\usepackage[T1]{fontenc}
\usepackage{lmodern}
\usepackage{cite}
\usepackage{amsmath,amssymb,amsfonts,amsthm}
\usepackage{mathrsfs}
\usepackage{graphicx}
\graphicspath{{fig/}}
\usepackage{booktabs}
\usepackage{multirow}
\usepackage{makecell}
\usepackage{array}
\usepackage{tabularx}
\usepackage{algorithm}
\usepackage{algorithmicx}
\usepackage{algpseudocode}
\usepackage{mathtools}
\usepackage{bm}
\usepackage{microtype}
\usepackage{stfloats}
\usepackage{needspace}
\usepackage{url}
\usepackage[hidelinks]{hyperref}
\algrenewcommand\algorithmicrequire{\textbf{Input:}}
\algrenewcommand\algorithmicensure{\textbf{Output:}}

\newcommand{\R}{\mathbb{R}}
\newcommand{\G}{\mathcal{G}}

\newcommand{\Pset}{\mathcal{P}}
\newcommand{\Qset}{\mathcal{Q}}

\newcommand{\tablelayout}{\setlength{\tabcolsep}{3pt}}
\newcommand{\pmaligned}[2]{\makebox[2.5em][r]{#1}$\pm$\makebox[2.5em][l]{#2}}

\title{Prototype-Guided Representation Learning for Open-Set Graph-Level Anomaly Detection}
\author{
\href{https://orcid.org/0000-0003-1918-5650}{Yunfei Zhang}\textsuperscript{1},
\href{https://orcid.org/0009-0008-6605-1595}{Yawen Zou}\textsuperscript{1},
\href{https://orcid.org/0009-0009-4148-413X}{Yijin Wei}\textsuperscript{1},
\href{https://orcid.org/0009-0008-4786-7679}{Shunsuke Sakai}\textsuperscript{2}\\
\href{https://orcid.org/0009-0000-7611-6016}{Zi Wang}\textsuperscript{3},
\href{https://orcid.org/0000-0001-7280-337X}{Chunzhi Gu}\textsuperscript{4},
\href{https://orcid.org/0000-0002-0845-9217}{Chao Zhang}\textsuperscript{5}\thanks{\raggedright
Corresponding author: \href{mailto:zhang@eng.u-toyama.ac.jp}{\nolinkurl{zhang@eng.u-toyama.ac.jp}} (Chao Zhang).
Other author emails:
\href{mailto:dr.yunfei.zhang@gmail.com}{\nolinkurl{dr.yunfei.zhang@gmail.com}} (Yunfei Zhang);
\href{mailto:d24c8004@ems.u-toyama.ac.jp}{\nolinkurl{d24c8004@ems.u-toyama.ac.jp}} (Yawen Zou);
\href{mailto:d26c2003@ems.u-toyama.ac.jp}{\nolinkurl{d26c2003@ems.u-toyama.ac.jp}} (Yijin Wei);
\href{mailto:sshunsuke0102@gmail.com}{\nolinkurl{sshunsuke0102@gmail.com}} (Shunsuke Sakai);
\href{mailto:f24l501h@mail.cc.niigata-u.ac.jp}{\nolinkurl{f24l501h@mail.cc.niigata-u.ac.jp}} (Zi Wang);
\href{mailto:gchunzhi@u-fukui.ac.jp}{\nolinkurl{gchunzhi@u-fukui.ac.jp}} (Chunzhi Gu).}\\[0.5em]
\small\textsuperscript{1}Graduate School of Science and Engineering, University of Toyama, Toyama, Japan\\
\small\textsuperscript{2}Department of Engineering, University of Fukui, Fukui, Japan\\
\small\textsuperscript{3}Grad. Sch. of Science \& Technology, Niigata University, Niigata, Japan\\
\small\textsuperscript{4}Faculty of Engineering, University of Fukui, Fukui, Japan\\
\small\textsuperscript{5}Faculty of Engineering, University of Toyama, Toyama, Japan
}
\date{}
\hypersetup{
    pdftitle={Prototype-Guided Representation Learning for Open-Set Graph-Level Anomaly Detection},
    pdfauthor={Yunfei Zhang, Yawen Zou, Yijin Wei, Shunsuke Sakai, Zi Wang, Chunzhi Gu, Chao Zhang},
    pdfsubject={Open-set graph-level anomaly detection},
    pdfkeywords={Graph anomaly detection, graph-level anomaly detection, open-set anomaly detection, graph neural networks, prototype learning, attention pooling},
    bookmarksnumbered=true
}

\begin{document}
\maketitle

\begin{abstract}
Supervised graph-level anomaly detection (GLAD) typically assumes that the anomaly classes encountered at test time are represented in training. In open-set GLAD, a detector trained on labeled normal graphs and seen anomalies must also recognize anomalies from previously unseen classes. We propose Open-Set Graph-Level Anomaly Detection (OSGLAD), a framework that uses learned normal patterns to guide both graph representation and anomaly scoring. OSGLAD first trains a graph encoder and clusters the embeddings of normal training graphs to obtain a set of prototypes. These prototypes provide a context for weighting nodes during graph readout, allowing different normal patterns to guide attention when multiple prototypes are used. A separate set of reference vectors is initialized from the prototypes and trained to score each graph by its highest cosine similarity to a reference. A low similarity to every reference yields a high anomaly score. On both open-set benchmarks, OSGLAD leads the evaluated methods on unseen anomalies in mean area under the receiver operating characteristic curve (AUROC) and mean area under the precision--recall curve (AUPR). Under closed-set evaluation, it achieves the highest AUROC on 11 of 12 datasets and the highest AUPR on eight.
\end{abstract}


\section{Introduction}
\label{sec:introduction}

Graphs provide a natural representation of relational data in molecular property prediction \cite{gilmer2017neural}, protein structure and function analysis \cite{smola2005protein}, collaboration-network modeling \cite{yanardag2015deep}, and community-aware influence optimization \cite{RefCommunityInfluence}. Anomalies in graph-structured data can occur at the level of a node, edge, subgraph, or entire graph \cite{RefGADSurvey}. We focus on graph-level anomaly detection (GLAD), where each graph is a detection instance. The task requires a representation of the entire graph \cite{yang2024state} that captures departures from normal patterns in its topology, node attributes, or their interactions \cite{RefGLADST,RefGLADC,RefGLocalKD,RefIGADCF}.

Supervised GLAD methods learn discriminative graph representations from labeled normal and anomalous graphs \cite{RefGLADST,RefIGADCF,yang2025learning}. Closed-set evaluation assumes that the anomaly types encountered at test time are represented during training. In applications such as molecular screening and fraud detection, however, the available labels may cover only previously observed abnormal patterns \cite{RefDevNet,RefAHL}. A detector that learns to recognize features specific to those patterns may assign a low anomaly score to a new type of anomaly.

\begin{figure*}[tb]
    \centering
    \includegraphics[width=0.8\textwidth]{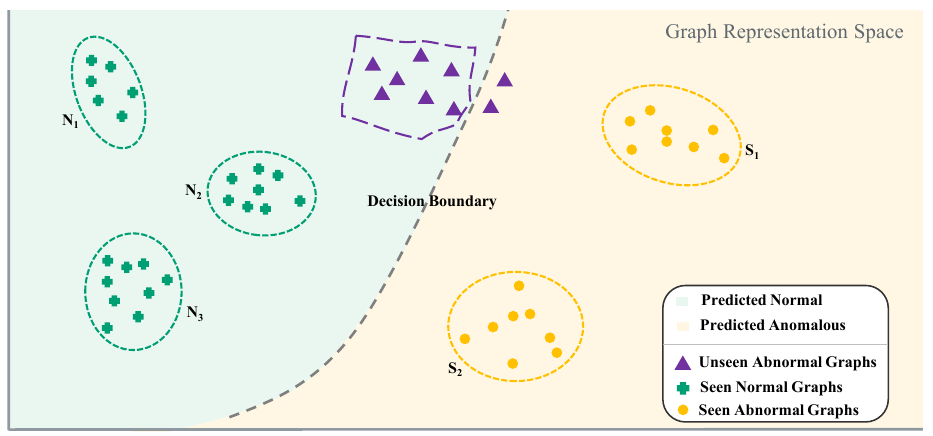}
    \caption{Open-set graph-level anomaly detection in a schematic representation space. Normal graphs form several modes ($N_1$--$N_3$). The detector learns a decision boundary from labeled normal graphs and seen anomaly types ($S_1$--$S_2$). Purple triangles represent anomalies from classes encountered only at test time. Those on the normal side of the boundary illustrate potential missed detections.}
    \label{fig:problem_setting}
\end{figure*}

The limited coverage of seen anomaly classes thus poses a fundamental challenge to generalizing supervised GLAD models to unseen anomalies. As illustrated in Figure~\ref{fig:problem_setting}, a boundary learned from labeled normal graphs and seen anomalies can place a previously unseen anomaly on the normal side. Yet the normal graphs themselves may occupy several distinct regions of the representation space, as illustrated by $N_1$--$N_3$. An unseen anomaly between these regions could lie on the normal side of the boundary while resembling none of the normal modes. This observation motivates assessing a graph's compatibility with more than one normal pattern.

Related work has examined open-set detection on graph-structured data. NSReg \cite{wang2025open} and DEMO \cite{yu2026dynamic} use labeled normal and anomalous nodes to detect unseen anomalies at the node level. At the graph level, out-of-distribution (OOD) methods identify graphs that depart from a training distribution under different supervision settings \cite{RefGraphDE,RefGOODD}. FGS-GLAD \cite{li2026exploring} studies domain generalization and subpopulation shifts, and DGPA \cite{ni2026disentangled} addresses cross-domain adaptation with partially labeled source graphs and unlabeled target graphs. However, these studies leave open how to leverage seen-anomaly supervision to detect unseen anomalies at the graph level.

We address this question with OSGLAD, a framework that uses normal graphs to guide both readout and scoring. After an initial training stage, OSGLAD clusters the embeddings of normal training graphs and periodically refreshes the resulting prototypes as the encoder changes. The prototypes provide a context for weighting nodes during readout, which can preserve information that would be diluted by mean pooling. A cosine scoring head uses a separate set of reference vectors initialized from the prototypes. Training on labeled normal graphs and seen anomalies encourages each normal graph to align with at least one reference and seen anomalies to have low similarity to all references. At test time, OSGLAD can assign a high anomaly score to a graph even if it resembles none of the seen anomaly types.

Our contributions are threefold.
\begin{itemize}
    \item We propose OSGLAD for open-set GLAD under seen-anomaly supervision. It represents heterogeneous normal patterns with prototypes learned from normal training graphs and uses compatibility with learned normal references to score test graphs.
    \item We develop prototype attention pooling to weight nodes during graph readout. The pooling prototypes are refreshed by clustering, while the cosine head learns its scoring references by backpropagation.
    \item We evaluate OSGLAD against GLADST, IGAD-CF, GADTrans, and their feature-controlled variants. OSGLAD obtains the highest mean unseen-anomaly AUROC and AUPR on both open-set benchmarks and remains competitive across 12 closed-set datasets.
\end{itemize}

\section{Related Work}
\label{sec:related_work}

\begingroup
\setlength{\emergencystretch}{1em}

\subsection{Graph Anomaly Detection}
\label{subsec:graph_anomaly_detection}

Graph anomaly detection examines unusual patterns at the node, edge, subgraph, and graph levels \cite{RefGADSurvey}. Graph neural networks (GNNs) use message passing and attention to learn representations of structure and attributes \cite{RefGCN,RefGAT,RefGNNSurvey}. At the node level, reconstruction-based and community-aware methods detect deviations in node attributes or neighborhoods \cite{RefDOMINANT,RefAnomalyDAE,RefSpecAE,RefComGA}, while contrastive approaches learn to distinguish nodes from their contexts \cite{RefGCCAD,RefANEMONE,RefCoLA}. To score an entire graph, the detector must construct comparable representations for graphs of different sizes and structures.

Early graph-level approaches combine structural descriptors, such as Weisfeiler--Lehman graph kernels and FGSD, with outlier detectors such as local outlier factor (LOF), isolation forest (IF), and one-class support vector machines (OCSVM) \cite{RefLOF,RefIF,RefOCSVM,shervashidze2011weisfeiler,RefFGSD}. Deep GLAD learns graph representations using detection-oriented objectives. Several methods operate without labeled anomalies. GLocalKD \cite{RefGLocalKD} measures global and local discrepancies between a teacher and a student, GLADC \cite{RefGLADC} uses contrastive learning, and OCGTL \cite{RefOCGTL} uses one-class graph transformation learning. Other work uses interpretable subgraph bottlenecks \cite{RefSIGNET} or studies graph augmentations for contrastive representation learning \cite{RefGraphCL}.

When labeled anomalies are available, supervised detectors can learn which patterns distinguish them from normal graphs. GLADST \cite{RefGLADST} compares student--teacher representation errors, IGAD-CF \cite{RefIGADCF} uses counterfactual augmentation and adaptive feature weighting to address class imbalance, and GADTrans \cite{yang2025learning} models graph--graph relationships through learnable subgraph extraction and a Transformer. Other approaches study separation in multiple representation spaces \cite{RefGLADD} and dual-discriminative learning for imbalanced GLAD \cite{RefIGAD}. These methods provide baselines that can use the same supervision as OSGLAD. Their closed-set performance leaves open how well patterns learned from seen anomalies transfer to unseen classes.

\subsection{Open-Set Graph Anomaly Detection}
\label{subsec:open_set_anomaly_detection}

Open-set recognition combines classification of known categories with rejection of unknown categories \cite{RefOpenMax,RefOpenSetRecognition}. In open-set supervised anomaly detection, the goal is to detect both known and previously unseen anomaly types \cite{RefAHL}. Recent approaches apply this objective to individual nodes. NSReg \cite{wang2025open} regularizes representations using the structure of normal nodes, and DEMO \cite{yu2026dynamic} uses dynamic multi-sample mixup and energy gradients to explore possible unseen node anomalies.

At the graph level, GraphDE \cite{RefGraphDE} and GOOD-D \cite{RefGOODD} address OOD detection by identifying graphs that depart from a training distribution. FGS-GLAD \cite{li2026exploring} studies domain generalization and subpopulation shifts, and DGPA \cite{ni2026disentangled} uses prototypical alignment for few-shot unsupervised domain adaptation. Our setting is defined by which anomaly classes are available during model development. Training and validation include labeled normal graphs and seen anomalies. At test time the detector also encounters graphs from anomaly classes absent from both sets.

\subsection{Graph Representation Learning}
\label{subsec:attention_prototype_related}

A graph readout maps a variable-sized set of node embeddings to a graph representation and should be invariant to node permutations \cite{zaheer2017deep}. Graph pooling encompasses both flat readout and hierarchical coarsening \cite{liu2022graph}. Mean pooling is permutation-invariant, but averaging can dilute a signal concentrated in a small subset of nodes. Learnable pooling methods offer ways to retain such information. DiffPool \cite{RefDiffPool} learns soft node-to-cluster assignments to form hierarchical representations, and SAGPool \cite{Lee2019SAGPool} computes node importance from features and graph topology.

Prototypes provide another way to guide representation learning. Graph Prototypical Networks \cite{ding2020graph} weight labeled nodes by their estimated informativeness to construct class prototypes for few-shot node classification. More recently, prototype-guided attention has used class prototypes constructed from labeled nodes to guide node representation learning \cite{Sun2026PGA}.

OSGLAD brings prototypes into graph-level readout by deriving them from normal training graphs. The pooling prototypes condition node attention. A separate set of trainable vectors, initialized from those prototypes, provides the references for anomaly scoring.

\endgroup

\section{Proposed Method}
\label{sec:method}

\subsection{Problem Definition}
\label{subsec:problem_definition}

We adopt the open-set supervised anomaly detection setting~\cite{RefAHL} and treat each graph as a single detection instance. The model learns from labeled normal graphs and seen anomalies and is evaluated on both seen and unseen anomalies.

We partition a collection of attributed graphs $\G=\{G_i\}_{i=1}^{N}$ into training, validation, and test sets, denoted by $\G_{\mathrm{tr}}$, $\G_{\mathrm{val}}$, and $\G_{\mathrm{te}}$. Each graph $G_i=(V_i,E_i,X_i)$ consists of a node set $V_i$, an edge set $E_i$, and a node-feature matrix $X_i\in\R^{n_i\times d}$, where $n_i=|V_i|$ and $d$ is the feature dimension. Each graph in $\G_{\mathrm{tr}}\cup\G_{\mathrm{val}}$ has a binary label $y_i\in\{0,1\}$ indicating a normal graph ($y_i=0$) or a seen anomaly ($y_i=1$). An anomaly class is \emph{unseen} if it appears only in $\G_{\mathrm{te}}$ and is excluded from training, validation, model selection, and hyperparameter tuning. The test set contains normal graphs, seen anomalies, and unseen anomalies. Our objective is to learn a score function $s(\cdot)$ that ranks anomalous graphs above normal graphs, including when the anomaly class is unseen.

\subsection{Overall Framework}
\label{subsec:overall_framework}

\begin{figure*}[tb]
\centering
\includegraphics[width=\linewidth]{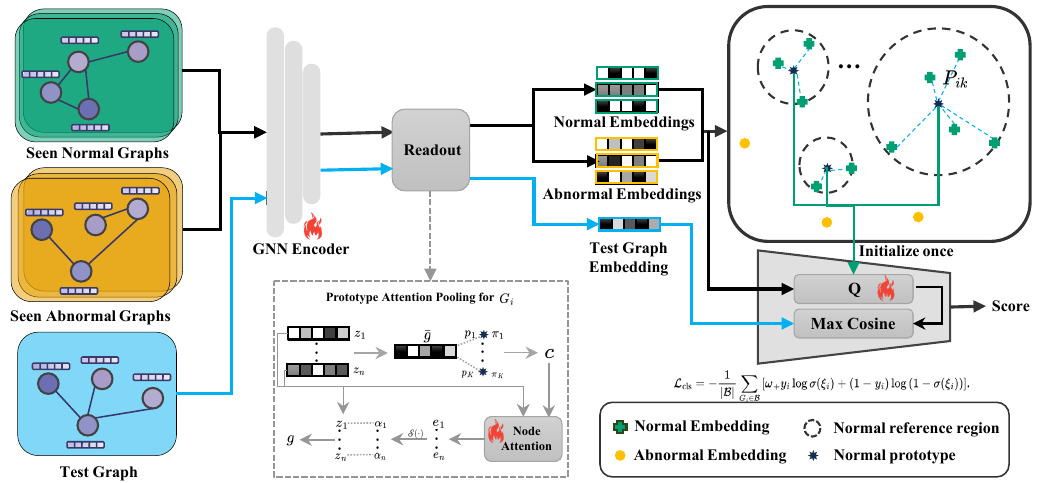}

\caption{OSGLAD framework. The encoder maps nodes to embeddings, which are pooled into graph representations. The pooling prototypes $\Pset$ come from clustering normal training graphs and provide the context for node attention. The scoring references $\Qset$ are initialized from $\Pset$ and then learned by backpropagation. A test graph receives a high anomaly score when its cosine similarity to every scoring reference is low. Dashed contours illustrate normal reference regions. The graph index $i$ is omitted in the dashed readout block.}
\label{fig:overall_framework}
\end{figure*}

\noindent\textbf{Readout and scoring.} OSGLAD uses normal training graphs to guide both graph-level readout and anomaly scoring, as illustrated in Fig.~\ref{fig:overall_framework}. A graph convolutional network (GCN) first maps nodes to embeddings. For graph-level readout, prototype attention pooling weights node embeddings using a context derived from $K$ non-parametric normal prototypes. This context can vary across graphs for $K>1$ and is shared across graphs for $K=1$. The cosine head compares the resulting graph embedding with trainable reference vectors and assigns higher anomaly scores to graphs with lower maximum similarity.
 
\noindent\textbf{Two-stage training.} We first train the encoder and scoring head with mean pooling on labeled normal graphs and seen anomalies. We cluster the resulting embeddings of normal training graphs to initialize the pooling prototypes, then copy the prototypes to the scoring references. In the second stage, we train the encoder, attention parameters, and scoring references jointly and refresh the pooling prototypes by reclustering. Both stages use the same class-weighted binary cross-entropy objective (Algorithm~\ref{alg:training}).

\subsection{Normal Prototype Initialization}
\label{subsec:graph_encoder}
\label{subsec:warm_up}

Normal prototype initialization begins with a three-layer graph convolutional network (GCN). Starting from the node features $Z_i^{(0)}=X_i$, the encoder computes
\begin{equation}
\begin{aligned}
    Z_i^{(\ell)}&=\operatorname{ReLU}\left(
    \hat A_i Z_i^{(\ell-1)}W^{(\ell)}+b^{(\ell)}
    \right),\\
    &\qquad \ell=1,2,3,
\end{aligned}
\end{equation}
where $\hat A_i$ is the symmetrically normalized adjacency matrix with self-loops, $W^{(\ell)}$ and $b^{(\ell)}$ are the trainable weight matrix and bias vector of the $\ell$-th layer, respectively. The final layer $Z_i=Z_i^{(3)}$ contains the embeddings $z_{i,v}$ of the nodes $v\in V_i$.

In the first stage, we train the encoder and cosine scoring head on labeled normal graphs and seen anomalies using the class-weighted binary cross-entropy loss in Eq.~\eqref{eq:classification_loss}. Each graph is represented by its mean-pooled embedding
\begin{equation}
    \bar g_i=\frac{1}{n_i}\sum_{v\in V_i}z_{i,v}.
    \label{eq:mean_pooling}
\end{equation}
At the end of this stage, we apply $K$-means to the mean-pooled embeddings of the normal training graphs. The $K$ cluster centers form the non-parametric normal prototypes $\Pset=\{p_k\}_{k=1}^{K}$.

\subsection{Prototype Attention Pooling}
\label{subsec:prototype_attention_pooling}

In the second stage, we keep the GCN encoder and replace mean pooling with prototype attention pooling. A graph's mean-pooled embedding $\bar g_i$ first determines how much weight to assign each normal prototype. The context for scoring individual nodes is the resulting weighted combination
\begin{equation}
\begin{aligned}
    \pi_{i,k}&=\frac{\exp\left(-\|\bar g_i-p_k\|_2^2/\tau_p\right)}
    {\sum_{j=1}^{K}\exp\left(-\|\bar g_i-p_j\|_2^2/\tau_p\right)},\\
    c_i&=\sum_{k=1}^{K}\pi_{i,k}p_k.
\end{aligned}
    \label{eq:prototype_weight}
\end{equation}
The soft assignments $\pi_{i,k}$ give greater weight to prototypes closer to $\bar g_i$ in squared Euclidean distance. For $K>1$, the temperature $\tau_p>0$ controls how strongly the context favors the nearest prototypes. For $K=1$, Eq.~\eqref{eq:prototype_weight} gives $\pi_{i,1}=1$ and $c_i=p_1$ for every graph, independent of $\tau_p$. Even with a shared context, node attention can vary with the node embeddings.
We combine $c_i$ with each node embedding to compute attention weights as follows:
\begin{equation}
\begin{aligned}
    e_{i,v}&=w_a^{\top}\tanh\left(W_z z_{i,v}+W_c c_i+b_a\right),\\
    \alpha_{i,v}&=\frac{\exp(e_{i,v})}{\sum_{u\in V_i}\exp(e_{i,u})}.
\end{aligned}
    \label{eq:node_attention_score}
\end{equation}
Here, $e_{i,v}$ is the score for node $v$, and $W_z$, $W_c$, $b_a$, and $w_a$ are trainable parameters. Normalization across nodes in $G_i$ gives weights $\alpha_{i,v}$ that sum to one. We use these weights to obtain the graph embedding
\begin{equation}
    g_i=\sum_{v\in V_i}\alpha_{i,v}z_{i,v}.
    \label{eq:graph_embedding}
\end{equation}
The weights $\alpha_{i,v}$ are learned through the graph-level training objective.

As the encoder changes during training, the initial prototypes may no longer represent the current embeddings of the normal graphs. We therefore refresh $\Pset$ every $R$ epochs by recomputing the attention-pooled embeddings of normal training graphs, reclustering them, and replacing the prototypes with  new centers.

\subsection{Anomaly Scoring and Training Objective}
\label{subsec:scoring_head}

We use the pooled embedding to measure how closely a graph matches a learned normal reference. A graph receives a high score when it matches none of the normal references closely. The cosine head maintains $K$ trainable reference vectors
$\Qset=\{q_k\}_{k=1}^{K}$. We initialize $\Qset$ randomly in the first stage. At the start of the second stage, we set $q_k\leftarrow p_k$. Subsequently, backpropagation updates $\Qset$ and periodic reclustering updates $\Pset$ independently. We measure the compatibility of $g_i$ with its best-matching reference by the maximum cosine similarity
\begin{equation}
    \rho_i=\max_{1\leq k\leq K}
    \frac{q_k^{\top}g_i}{\|q_k\|_2\|g_i\|_2}.
    \label{eq:cosine_similarity}
\end{equation}
A high $\rho_i$ means that at least one reference aligns closely with $g_i$. A low $\rho_i$ means that even the best-matching reference aligns poorly.

We convert this measure of normality into an anomaly score through
\begin{equation}
    \ell_i=\beta\left(\delta-\tau_c\rho_i\right),
    \qquad
    p_i^{\mathrm{anom}}=\sigma(\ell_i),
    \label{eq:anomaly_logit}
\end{equation}
where $\sigma(\cdot)$ is the sigmoid function, $\tau_c>0$ and $\beta>0$ are scaling factors, and $\delta$ is an offset. Lower maximum similarity gives a higher score $p_i^{\mathrm{anom}}$. Treating anomalies as the positive class, we train on the $N_{\mathrm{tr}}$ labeled graphs with the class-weighted binary cross-entropy loss
\begin{equation}
\begin{aligned}
    \mathcal{L}_{\mathrm{cls}}^{\mathrm{BCE}}
    &=-\frac{1}{N_{\mathrm{tr}}}
    \sum_{i=1}^{N_{\mathrm{tr}}}
    \Big[
        \omega_{+}y_i\log p_i^{\mathrm{anom}}\\
        &\qquad\qquad +(1-y_i)\log(1-p_i^{\mathrm{anom}})
    \Big].
    \label{eq:classification_loss}
\end{aligned}
\end{equation}
The positive-class weight $\omega_{+}=N_{\mathrm{normal}}/N_{\mathrm{anomaly}}$ is the ratio of normal to seen-anomaly graphs in the training set and stays fixed throughout training. This loss encourages normal graphs to align closely with at least one reference and seen anomalies to have low similarity to every reference.

\begin{algorithm}[!t]
\caption{Training procedure of OSGLAD}
\label{alg:training}
\begin{algorithmic}[1]
\Require Training graphs $\G_{\mathrm{tr}}$ with labels $y_i$; number of prototypes $K$; second-stage epochs $T_m$; prototype refresh interval $R$.
\Ensure Trained encoder, attention module, and reference vectors $\Qset$; final normal prototypes $\Pset$.

\Statex \textbf{Stage 1: Normal prototype initialization}
\State Train the encoder and scoring head using the mean-pooled graph embeddings $\bar g_i$ in Eq.~\eqref{eq:mean_pooling} by minimizing Eq.~\eqref{eq:classification_loss}.
\State Apply $K$-means to the mean-pooled embeddings of the normal training graphs to obtain $\Pset=\{p_k\}_{k=1}^{K}$.

\Statex \textbf{Stage 2: Training with prototype attention pooling}
\State Reinitialize the reference vectors as $q_k\leftarrow p_k$ for $k=1,\ldots,K$.
\For{$t=1,\ldots,T_m$}
    \For{each mini-batch}
        \State Encode each $G_i$ into $Z_i$ and compute $\bar g_i$ using Eq.~\eqref{eq:mean_pooling}.
        \State Compute the normal context $c_i$ from $\bar g_i$ and $\Pset$ using Eq.~\eqref{eq:prototype_weight}.
        \State Compute $\alpha_{i,v}$ and $g_i$ using Eqs.~\eqref{eq:node_attention_score} and~\eqref{eq:graph_embedding}.
        \State Compute $p_i^{\mathrm{anom}}$ from $g_i$ and $\Qset$ using Eqs.~\eqref{eq:cosine_similarity}--\eqref{eq:anomaly_logit}.
        \State Update the encoder, attention module, and $\Qset$ by minimizing Eq.~\eqref{eq:classification_loss}, while keeping $\Pset$ fixed.
    \EndFor
    \If{$t \bmod R = 0$}
        \State Recompute $g_i$ for all normal training graphs without gradient updates.
        \State Update $\Pset$ using the $K$-means centers of these embeddings, while keeping $\Qset$ unchanged.
    \EndIf
\EndFor
\end{algorithmic}
\end{algorithm}

\subsection{Inference and Anomaly Scoring}
\label{subsec:inference}

At inference, we fix the trained parameters and the final normal prototypes $\Pset$. For each test graph, the encoder produces node embeddings and their mean $\bar g_i$. Soft assignments of $\bar g_i$ to $\Pset$ determine the context $c_i$ for attention pooling, which produces $g_i$. The scoring head then assigns the anomaly score
\begin{equation}
    s(G_i)=p_i^{\mathrm{anom}}
    =\sigma\!\left[\beta\left(\delta-\tau_c\rho_i\right)\right],
    \label{eq:inference_score}
\end{equation}
where $\rho_i$ is the maximum similarity between $g_i$ and the trained references $\Qset$ in Eq.~\eqref{eq:cosine_similarity}. We rank test graphs in descending order of $s(G_i)$.

\section{Experiments}
\label{sec:experiments}

\subsection{Research Questions}
\label{subsec:research_questions}

We evaluate OSGLAD from three perspectives.
\begin{itemize}
    \item \textbf{RQ1.} How well does OSGLAD detect anomaly classes held out during training and validation?
    \item \textbf{RQ2.} How well does it detect anomalies when all test classes are represented during training?
    \item \textbf{RQ3.} How much do prototype attention pooling and periodic prototype updates contribute to detection performance?
\end{itemize}
We first compare OSGLAD with supervised baselines under the open-set and closed-set protocols. We then examine its components through ablations and vary the prototype count and assignment temperature to assess sensitivity.

\subsection{Datasets}
\label{subsec:datasets}

We evaluate OSGLAD on benchmark datasets from bioinformatics, molecular, and social network domains. These datasets vary in graph size, class balance, and available node features, providing diverse settings for evaluation. Several datasets, including ENZYMES, IMDB-BINARY, and IMDB-MULTI, are obtained from TUDataset~\cite{morris2020tudataset}. Table~\ref{tab:dataset_statistics} summarizes the dataset statistics, including the availability of discrete node labels and continuous node attributes, which determines the input features used by OSGLAD and its feature-controlled baselines.

\begin{table}[!tp]
\centering
\footnotesize
\caption{Dataset statistics. ``Yes'' and ``No'' indicate whether node labels or node attributes are available.}
\label{tab:dataset_statistics}
\setlength{\tabcolsep}{1.5pt}
\resizebox{\columnwidth}{!}{%
\begin{tabular}{lrrrrccc}
\toprule
Dataset & Graphs & \makecell{Avg.\\nodes} & \makecell{Avg.\\edges} & \makecell{Node\\labels} & \makecell{Node\\attrs.} & Classes & \makecell{Class\\distribution} \\
\midrule
HSE & 8,417 & 16.89 & 17.22 & Yes & No & 2 & 7,979 / 438 \\
MMP & 7,558 & 17.62 & 17.97 & Yes & No & 2 & 6,378 / 1,180 \\
P53 & 8,903 & 17.92 & 18.33 & Yes & No & 2 & 8,338 / 565 \\
PPAR & 8,451 & 17.38 & 17.72 & Yes & No & 2 & 8,214 / 237 \\
AIDS & 2,000 & 15.69 & 16.20 & Yes & Yes & 2 & 400 / 1,600 \\
BZR & 405 & 35.75 & 38.36 & Yes & Yes & 2 & 319 / 86 \\
COX2 & 467 & 41.22 & 43.45 & Yes & Yes & 2 & 365 / 102 \\
DHFR & 756 & 42.43 & 44.54 & Yes & Yes & 2 & 295 / 461 \\
NCI1 & 4,110 & 29.87 & 32.3 & Yes & No & 2 & 2,053 / 2,057 \\
ENZYMES & 600 & 32.63 & 62.14 & Yes & Yes & 6 & balanced \\
hERG & 655 & 26.48 & 28.77 & Yes & Yes & 2 & 204 / 451 \\
IMDB-BINARY & 1,000 & 19.77 & 96.53 & No & No & 2 & balanced \\
IMDB-MULTI & 1,500 & 13.00 & 65.94 & No & No & 3 & balanced \\
\bottomrule
\end{tabular}%
}
\end{table}

\subsection{Experimental Protocols}
\label{subsec:experimental_protocols}

\noindent\textbf{Closed-set evaluation.} All anomaly types encountered at test time are represented in the labeled training set. On a graph classification benchmark, the choice of which class to treat as anomalous can substantially affect detection performance~\cite{RefZhaoAkoglu2023}. We therefore evaluate each class of a binary dataset as anomalous in a separate task and apply the same procedure to each of the six ENZYMES classes. Tables~\ref{tab:closed_set_task_auroc_appendix} and~\ref{tab:closed_set_task_aupr_appendix} give the results for each assignment.

\noindent\textbf{Open-set evaluation.} On ENZYMES and IMDB-MULTI, we hold out one anomaly class per task. The remaining classes supply the normal graphs and seen anomalies used for training and validation. The test set contains normal graphs, seen anomalies, and unseen anomalies, allowing us to assess detection of the held-out class separately. Table~\ref{tab:open_set_protocol} lists the class assignments.

\begin{table}[t]
\centering
\footnotesize
\caption{Open-set task definitions. Each row gives the normal classes, the anomaly classes seen during training and validation, and the anomaly class held out for testing.}
\label{tab:open_set_protocol}
\setlength{\tabcolsep}{2.5pt}
\begingroup
\renewcommand{\tabularxcolumn}[1]{m{#1}}
\begin{tabularx}{\columnwidth}{@{}c*{4}{>{\centering\arraybackslash}X}@{}}
\toprule
Dataset & Task ID & \makecell{Normal\\classes} & \makecell{Seen\\anomaly\\classes} & \makecell{Unseen\\anomaly\\class} \\
\midrule
ENZYMES & T1 & \{1, 2, 3\} & \{4, 5\} & \{0\} \\
ENZYMES & T2 & \{2, 3, 4\} & \{0, 5\} & \{1\} \\
ENZYMES & T3 & \{3, 4, 5\} & \{0, 1\} & \{2\} \\
ENZYMES & T4 & \{0, 4, 5\} & \{1, 2\} & \{3\} \\
ENZYMES & T5 & \{0, 1, 5\} & \{2, 3\} & \{4\} \\
ENZYMES & T6 & \{0, 1, 2\} & \{3, 4\} & \{5\} \\
IMDB-MULTI & T1 & \{2\} & \{1\} & \{0\} \\
IMDB-MULTI & T2 & \{1\} & \{2\} & \{0\} \\
IMDB-MULTI & T3 & \{2\} & \{0\} & \{1\} \\
IMDB-MULTI & T4 & \{0\} & \{2\} & \{1\} \\
IMDB-MULTI & T5 & \{1\} & \{0\} & \{2\} \\
IMDB-MULTI & T6 & \{0\} & \{1\} & \{2\} \\
\bottomrule
\end{tabularx}
\endgroup
\end{table}

\subsection{Evaluation Metrics}
\label{subsec:evaluation_metrics}

We evaluate the ranking of graphs by anomaly score using the area under the receiver operating characteristic curve (AUROC) and the area under the precision--recall curve (AUPR). Anomalies are the positive class. AUROC measures how well the scores rank anomalies above normal graphs. AUPR summarizes the trade-off between precision and recall and is particularly informative under class imbalance~\cite{davis2006relationship,saito2015precision}. Higher values are better for both metrics.

For each open-set task we report three rankings, all with normal test graphs as negatives. The \textit{unseen} ranking includes only held-out anomalies as positives, the \textit{seen} ranking includes only anomalies from classes represented during training, and the \textit{overall} ranking includes both. For each closed-set task, positives are the test graphs from the designated anomaly class.

For each task, we report the mean and standard deviation across five random seeds. To summarize a dataset, we first average the runs within each task, then report the equally weighted mean and population standard deviation of those task means. The standard deviation in a task-level table describes variation across runs, while the spread in a dataset-level table describes variation across class assignments. Each open-set dataset contributes six tasks.

In baseline comparisons, bold and underlined values mark the highest and second-highest means in each row. A dash indicates that the feature-controlled variant duplicates the original configuration, whose reported result applies to both.

\subsection{Baselines and Feature-Controlled Adaptation}
\label{subsec:baselines_feature_adaptation}

We compare OSGLAD with three supervised graph-level detectors that can use the same normal and seen-anomaly labels, namely GLADST~\cite{RefGLADST}, IGAD-CF~\cite{RefIGADCF}, and GADTrans~\cite{yang2025learning}.

Input features can influence these comparisons independently of the detection architecture. For each baseline we therefore report its original configuration and a variant (GLADST+, IGAD-CF+, or GADTrans+) whose primary node features match those of OSGLAD as closely as the architecture permits. The plus sign denotes this change in inputs.

OSGLAD uses continuous node attributes where available and appends one-hot encodings of discrete node labels when both are provided. If a dataset has only node labels, their one-hot encodings serve as the input. If neither attributes nor labels are available, node degree supplies a one-dimensional structural feature~\cite{RefNodeFeatureCui2022,RefIGADCF}.

GLADST uses node attributes when available and degree-based features otherwise. GLADST+ adopts the OSGLAD input construction with the original GLADST architecture and training procedure. On IMDB-BINARY and IMDB-MULTI, both configurations use the same degree-based features, so we report GLADST once.

IGAD-CF uses identity-based node representations as its primary input and processes degree information in a separate branch. IGAD-CF+ changes only the primary input to match OSGLAD and retains the degree branch.

GADTrans uses one-hot node labels where available and node degree otherwise. For GADTrans+, we use the OSGLAD input construction. The two configurations coincide on HSE, MMP, P53, PPAR, NCI1, and IMDB-BINARY in the closed-set experiments and on IMDB-MULTI in the open-set experiments. We report the original result in each of these cases.

\subsection{Open-set Results}
\label{subsec:open_set_results}

\begin{figure*}[!t]
    \centering
    \includegraphics[width=0.8\linewidth]{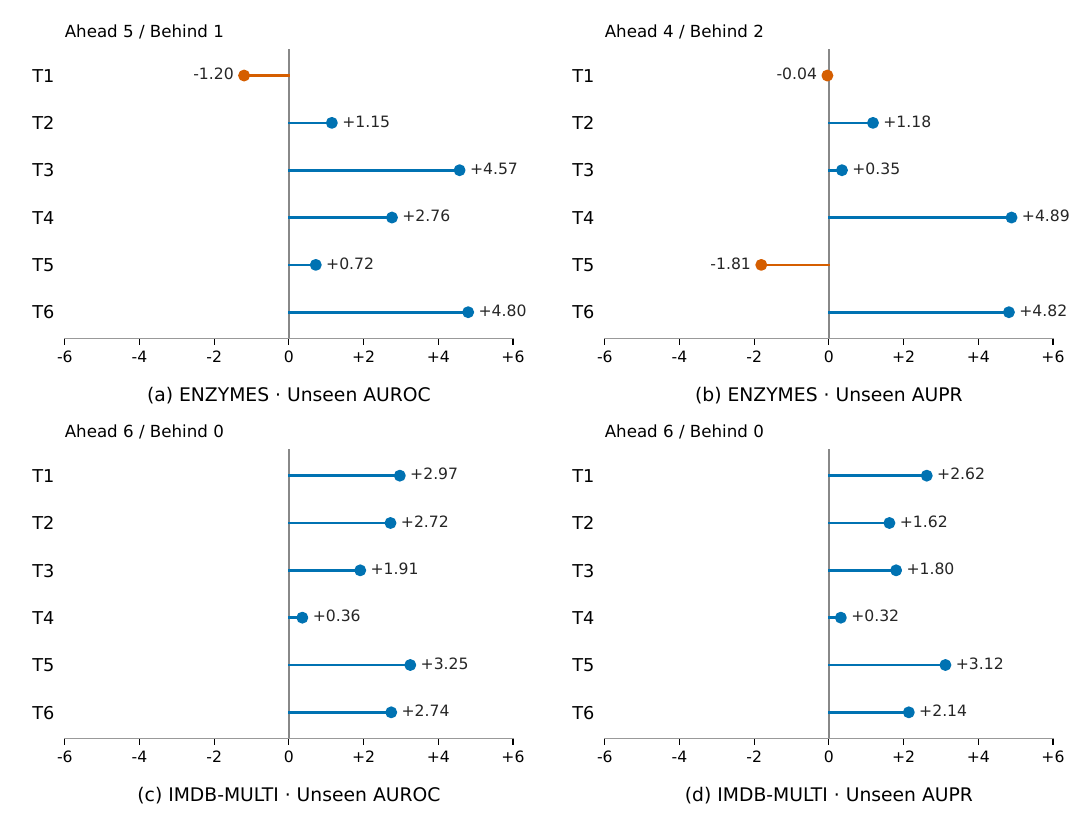}
    \caption{Open-set task-level differences in unseen AUROC and AUPR on (a,b) ENZYMES and (c,d) IMDB-MULTI. Each point shows OSGLAD minus the strongest external baseline for that task and metric, in percentage points. The comparator is selected from all reported external methods and their feature-controlled variants. Differences and Ahead/Tie/Behind counts are computed from the task-level means reported to two decimal places in the corresponding appendix tables. Positive (blue) and negative (orange) values indicate higher and lower means for OSGLAD, respectively. Horizontal segments connect zero to the task difference and do not represent confidence intervals.}
    \label{fig:open_set_task_deltas}
\end{figure*}

\noindent\textbf{Detection of held-out classes.}
On ENZYMES, OSGLAD achieves dataset-level mean unseen AUROC and AUPR scores of 74.81\% and 74.84\% (Table~\ref{tab:open_set_dataset}), outperforming GADTrans+, the strongest external baseline on both metrics, by 4.03 and 3.20 percentage points, respectively. At the task level, OSGLAD achieves higher mean unseen AUROC on five of six tasks and higher mean unseen AUPR on four (Figure~\ref{fig:open_set_task_deltas}). The exceptions are T1 for unseen AUROC and T1 and T5 for unseen AUPR. On IMDB-MULTI, OSGLAD achieves unseen AUROC and AUPR scores of 66.45\% and 86.57\%, exceeding those of GADTrans by 4.29 and 3.34 percentage points, respectively. It also leads on all six tasks for both unseen metrics (Figure~\ref{fig:open_set_task_deltas}).

Across the two datasets, OSGLAD leads on 11 of 12 tasks for unseen AUROC and 10 of 12 for unseen AUPR. It also achieves the highest dataset-level mean seen and overall AUROC and AUPR on both benchmarks. The
gains on held-out classes thus accompany competitive detection of the anomaly classes used for supervision. Tables~\ref{tab:open_set_task_auroc_appendix} and~\ref{tab:open_set_task_aupr_appendix} report task-level AUROC and unseen AUPR, respectively.

\begin{table*}[!t]
\centering
\scriptsize
\caption{Open-set graph-level anomaly detection (\%). Entries give the mean and population standard deviation across the six task means for each dataset.}
\label{tab:open_set_dataset}
\tablelayout
\resizebox{\textwidth}{!}{%
\begin{tabular}{llccccccc}
\toprule
Dataset & Metric & GLADST\cite{RefGLADST} & GLADST+\cite{RefGLADST} & IGAD-CF\cite{RefIGADCF} & IGAD-CF+\cite{RefIGADCF} & GADTrans\cite{yang2025learning} & GADTrans+\cite{yang2025learning} & OSGLAD \\
\midrule
ENZYMES & Unseen AUROC & 67.24$\pm$7.70 & 67.64$\pm$7.67 & 60.58$\pm$4.26 & 64.60$\pm$3.53 & 66.37$\pm$4.04 & \underline{70.78$\pm$5.68} & \textbf{74.81$\pm$5.76} \\
ENZYMES & Seen AUROC & 71.41$\pm$3.58 & 72.94$\pm$2.70 & 72.40$\pm$2.96 & 74.92$\pm$5.13 & 75.50$\pm$2.96 & \underline{80.17$\pm$2.86} & \textbf{82.15$\pm$3.72} \\
ENZYMES & Overall AUROC & 68.81$\pm$5.08 & 69.63$\pm$4.23 & 65.01$\pm$1.82 & 68.48$\pm$2.21 & 69.79$\pm$2.90 & \underline{74.30$\pm$3.22} & \textbf{77.56$\pm$2.92} \\
ENZYMES & Unseen AUPR & 67.18$\pm$6.70 & 68.12$\pm$6.91 & 62.61$\pm$4.43 & 65.89$\pm$1.71 & 67.83$\pm$4.48 & \underline{71.64$\pm$5.68} & \textbf{74.84$\pm$4.37} \\
ENZYMES & Seen AUPR & 61.79$\pm$2.66 & 63.09$\pm$3.62 & 64.53$\pm$2.91 & 66.68$\pm$6.81 & 67.66$\pm$4.22 & \underline{73.32$\pm$2.83} & \textbf{75.29$\pm$4.36} \\
ENZYMES & Overall AUPR & 76.85$\pm$2.81 & 77.43$\pm$2.86 & 76.24$\pm$1.74 & 78.42$\pm$2.17 & 79.31$\pm$2.36 & \underline{82.50$\pm$2.51} & \textbf{85.28$\pm$1.43} \\
IMDB-MULTI & Unseen AUROC & 54.69$\pm$4.70 & -- & 58.06$\pm$2.55 & 56.22$\pm$5.23 & \underline{62.16$\pm$7.73} & -- & \textbf{66.45$\pm$6.19} \\
IMDB-MULTI & Seen AUROC & 53.57$\pm$2.06 & -- & 63.66$\pm$2.63 & 55.84$\pm$1.57 & \underline{64.60$\pm$6.81} & -- & \textbf{66.47$\pm$7.74} \\
IMDB-MULTI & Overall AUROC & 54.43$\pm$3.51 & -- & 59.36$\pm$2.21 & 56.13$\pm$3.94 & \underline{62.73$\pm$6.67} & -- & \textbf{66.46$\pm$5.35} \\
IMDB-MULTI & Unseen AUPR & 79.82$\pm$2.88 & -- & 81.62$\pm$1.18 & 80.35$\pm$2.28 & \underline{83.23$\pm$4.06} & -- & \textbf{86.57$\pm$2.90} \\
IMDB-MULTI & Seen AUPR & 53.79$\pm$1.81 & -- & 63.20$\pm$1.91 & 55.26$\pm$2.20 & \underline{64.34$\pm$6.67} & -- & \textbf{65.95$\pm$7.01} \\
IMDB-MULTI & Overall AUPR & 83.50$\pm$1.33 & -- & 86.07$\pm$0.95 & 84.13$\pm$1.17 & \underline{86.63$\pm$3.06} & -- & \textbf{89.56$\pm$2.22} \\
\bottomrule
\end{tabular}%
}
\end{table*}

\subsection{Closed-set Results}
\label{subsec:closed_set_results}

When all anomaly classes are represented in training, OSGLAD achieves the highest dataset-level mean AUROC on 11 of the 12 benchmarks (Table~\ref{tab:closed_set_dataset}), except for AIDS, where IGAD-CF leads. The advantage is less consistent for AUPR. OSGLAD ranks first on eight datasets, GADTrans leads on HSE, MMP, and P53, and IGAD-CF leads on AIDS. These results indicate that OSGLAD remains competitive under conventional supervision, although its relative advantage varies across metrics and datasets.

\begin{table*}[!t]
\centering
\scriptsize
\caption{Closed-set graph-level anomaly detection (\%). Entries give the mean and population standard deviation across task means, with each class treated as anomalous in turn.}
\label{tab:closed_set_dataset}
\tablelayout
\resizebox{\textwidth}{!}{%
\begin{tabular}{llccccccc}
\toprule
Dataset & Metric & GLADST\cite{RefGLADST} & GLADST+\cite{RefGLADST} & IGAD-CF\cite{RefIGADCF} & IGAD-CF+\cite{RefIGADCF} & GADTrans\cite{yang2025learning} & GADTrans+\cite{yang2025learning} & OSGLAD \\
\midrule
HSE & AUROC & \pmaligned{54.99}{1.70} & \pmaligned{66.93}{0.25} & \pmaligned{56.64}{0.66} & \pmaligned{65.75}{0.60} & \underline{\pmaligned{77.75}{0.45}} & -- & \textbf{\pmaligned{78.98}{1.58}} \\
HSE & AUPR & \pmaligned{51.15}{44.38} & \pmaligned{56.72}{40.23} & \pmaligned{51.20}{44.36} & \pmaligned{54.19}{42.56} & \textbf{\pmaligned{65.19}{31.79}} & -- & \underline{\pmaligned{64.69}{33.93}} \\
MMP & AUROC & \pmaligned{62.48}{0.45} & \pmaligned{71.50}{0.14} & \pmaligned{69.56}{0.08} & \pmaligned{76.31}{0.35} & \underline{\pmaligned{89.63}{0.09}} & -- & \textbf{\pmaligned{91.13}{1.10}} \\
MMP & AUPR & \pmaligned{56.09}{33.42} & \pmaligned{61.47}{30.98} & \pmaligned{59.61}{32.74} & \pmaligned{66.51}{27.65} & \textbf{\pmaligned{82.90}{13.75}} & -- & \underline{\pmaligned{80.34}{17.99}} \\
P53 & AUROC & \pmaligned{73.61}{0.23} & \pmaligned{64.58}{0.36} & \pmaligned{64.01}{0.98} & \pmaligned{65.22}{0.47} & \underline{\pmaligned{85.76}{0.01}} & -- & \textbf{\pmaligned{85.97}{1.02}} \\
P53 & AUPR & \pmaligned{56.88}{40.59} & \pmaligned{54.36}{41.73} & \pmaligned{53.25}{42.38} & \pmaligned{53.90}{42.28} & \textbf{\pmaligned{70.44}{27.29}} & -- & \underline{\pmaligned{65.76}{33.30}} \\
PPAR & AUROC & \pmaligned{59.93}{0.19} & \pmaligned{66.32}{0.12} & \pmaligned{61.02}{0.11} & \pmaligned{57.64}{0.80} & \underline{\pmaligned{80.30}{3.19}} & -- & \textbf{\pmaligned{83.33}{1.80}} \\
PPAR & AUPR & \pmaligned{51.39}{46.54} & \pmaligned{55.56}{42.78} & \pmaligned{51.26}{46.64} & \pmaligned{50.76}{46.97} & \underline{\pmaligned{60.85}{37.46}} & -- & \textbf{\pmaligned{63.33}{35.91}} \\
AIDS & AUROC & \pmaligned{77.86}{0.55} & \pmaligned{86.26}{0.26} & \textbf{\pmaligned{99.69}{0.02}} & \pmaligned{97.60}{0.08} & \pmaligned{97.74}{0.01} & \pmaligned{98.71}{0.03} & \underline{\pmaligned{99.56}{0.07}} \\
AIDS & AUPR & \pmaligned{73.13}{19.20} & \pmaligned{84.34}{10.76} & \textbf{\pmaligned{99.72}{0.13}} & \pmaligned{97.69}{1.28} & \pmaligned{97.28}{1.27} & \pmaligned{98.64}{0.27} & \underline{\pmaligned{99.39}{0.50}} \\
BZR & AUROC & \pmaligned{79.98}{0.20} & \pmaligned{83.23}{0.23} & \pmaligned{85.91}{0.26} & \pmaligned{79.49}{0.61} & \underline{\pmaligned{88.36}{0.38}} & \pmaligned{87.95}{0.01} & \textbf{\pmaligned{89.64}{0.25}} \\
BZR & AUPR & \pmaligned{76.20}{17.29} & \pmaligned{78.98}{15.57} & \pmaligned{82.83}{12.12} & \pmaligned{78.00}{14.58} & \pmaligned{82.76}{12.59} & \underline{\pmaligned{83.19}{12.35}} & \textbf{\pmaligned{85.17}{12.06}} \\
COX2 & AUROC & \pmaligned{70.05}{0.61} & \pmaligned{75.02}{0.19} & \pmaligned{74.27}{0.32} & \pmaligned{74.43}{0.38} & \pmaligned{84.09}{0.17} & \underline{\pmaligned{85.64}{0.15}} & \textbf{\pmaligned{87.37}{0.19}} \\
COX2 & AUPR & \pmaligned{65.67}{23.01} & \pmaligned{69.57}{21.35} & \pmaligned{68.61}{22.44} & \pmaligned{71.64}{17.92} & \underline{\pmaligned{80.05}{13.97}} & \pmaligned{79.52}{15.32} & \textbf{\pmaligned{82.36}{13.82}} \\
DHFR & AUROC & \pmaligned{78.26}{0.15} & \pmaligned{80.63}{0.19} & \pmaligned{84.69}{0.17} & \pmaligned{74.84}{0.38} & \underline{\pmaligned{88.26}{0.10}} & \pmaligned{84.64}{0.06} & \textbf{\pmaligned{89.01}{0.12}} \\
DHFR & AUPR & \pmaligned{77.10}{6.14} & \pmaligned{79.71}{5.45} & \pmaligned{84.01}{5.13} & \pmaligned{72.95}{9.31} & \underline{\pmaligned{86.76}{4.60}} & \pmaligned{84.07}{3.81} & \textbf{\pmaligned{87.97}{3.66}} \\
NCI1 & AUROC & \pmaligned{63.07}{0.20} & \pmaligned{76.07}{0.22} & \pmaligned{69.40}{0.28} & \pmaligned{69.51}{1.10} & \underline{\pmaligned{85.34}{0.04}} & -- & \textbf{\pmaligned{88.57}{1.13}} \\
NCI1 & AUPR & \pmaligned{61.97}{0.02} & \pmaligned{74.23}{1.98} & \pmaligned{68.67}{2.06} & \pmaligned{68.33}{2.27} & \underline{\pmaligned{84.34}{0.01}} & -- & \textbf{\pmaligned{87.03}{0.78}} \\
ENZYMES & AUROC & \pmaligned{70.16}{7.25} & \pmaligned{70.89}{7.28} & \pmaligned{77.01}{5.35} & \pmaligned{73.04}{3.63} & \pmaligned{84.36}{2.91} & \underline{\pmaligned{87.82}{3.75}} & \textbf{\pmaligned{92.09}{3.79}} \\
ENZYMES & AUPR & \pmaligned{38.51}{7.93} & \pmaligned{39.24}{7.65} & \pmaligned{49.98}{7.40} & \pmaligned{42.82}{4.56} & \pmaligned{59.84}{7.06} & \underline{\pmaligned{67.56}{7.91}} & \textbf{\pmaligned{74.35}{8.03}} \\
hERG & AUROC & \pmaligned{77.90}{0.07} & \pmaligned{82.10}{0.14} & \pmaligned{74.10}{0.40} & \pmaligned{81.78}{0.04} & \pmaligned{82.36}{0.18} & \underline{\pmaligned{86.09}{0.25}} & \textbf{\pmaligned{89.60}{0.51}} \\
hERG & AUPR & \pmaligned{77.29}{8.94} & \pmaligned{81.20}{7.81} & \pmaligned{73.56}{9.30} & \pmaligned{80.58}{8.75} & \pmaligned{80.84}{8.54} & \underline{\pmaligned{84.09}{7.90}} & \textbf{\pmaligned{87.43}{7.74}} \\
IMDB-BINARY & AUROC & \pmaligned{56.11}{0.48} & -- & \pmaligned{70.04}{0.62} & \pmaligned{59.25}{0.43} & \underline{\pmaligned{78.87}{0.07}} & -- & \textbf{\pmaligned{82.48}{0.47}} \\
IMDB-BINARY & AUPR & \pmaligned{56.03}{0.55} & -- & \pmaligned{70.14}{1.26} & \pmaligned{59.16}{0.24} & \underline{\pmaligned{79.33}{1.06}} & -- & \textbf{\pmaligned{82.09}{1.78}} \\
\bottomrule
\end{tabular}%
}
\end{table*}

\subsection{Ablation Study}
\label{subsec:ablation_study}

We compare three variants under the same training and evaluation conditions within each task. OSGLAD- uses global mean pooling, while Fixed-P uses prototype attention pooling with pooling prototypes $\Pset$ fixed at the cluster centers obtained after warm-up. The encoder, attention parameters, and scoring references $\Qset$ of Fixed-P remain trainable. The full OSGLAD model additionally refreshes $\Pset$ periodically. Thus, comparing Fixed-P with OSGLAD- measures the change from mean pooling to the complete fixed-prototype attention module. Comparing OSGLAD with Fixed-P isolates the additional effect of refreshing the pooling prototypes.

\begin{table*}[!t]
\centering
\small
\caption{Open-set ablation. Entries give the mean and population standard deviation across six task means (\%). The two rightmost columns report gains in percentage points (pp).}
\label{tab:ablation}
\tablelayout
\resizebox{0.7\textwidth}{!}{%
\begin{tabular}{llccccc}
\toprule
Setting & Metric & OSGLAD- & Fixed-P & OSGLAD & $\Delta_{\mathrm{Total}}$ (pp) & $\Delta_{\mathrm{Update}}$ (pp) \\
\midrule
\multirow{6}{*}{\makecell[l]{Open-set\\(ENZYMES)}} & Unseen AUROC & 70.55$\pm$4.63 & 72.32$\pm$5.02 & \textbf{74.81$\pm$5.76} & +4.26 & +2.49 \\
 & Seen AUROC & 79.80$\pm$3.46 & 81.26$\pm$3.51 & \textbf{82.15$\pm$3.72} & +2.35 & +0.89 \\
 & Overall AUROC & 74.02$\pm$3.00 & 75.67$\pm$2.88 & \textbf{77.56$\pm$2.92} & +3.55 & +1.89 \\
 & Unseen AUPR & 71.53$\pm$4.02 & 72.10$\pm$4.46 & \textbf{74.84$\pm$4.37} & +3.30 & +2.74 \\
 & Seen AUPR & 73.18$\pm$4.01 & 74.26$\pm$4.07 & \textbf{75.29$\pm$4.36} & +2.11 & +1.04 \\
 & Overall AUPR & 82.07$\pm$1.97 & 83.36$\pm$1.78 & \textbf{85.28$\pm$1.43} & +3.22 & +1.92 \\
\midrule
\multirow{6}{*}{\makecell[l]{Open-set\\(IMDB-MULTI)}} & Unseen AUROC & 61.74$\pm$7.11 & 64.18$\pm$6.16 & \textbf{66.45$\pm$6.19} & +4.71 & +2.27 \\
 & Seen AUROC & 63.59$\pm$6.53 & 65.30$\pm$7.50 & \textbf{66.47$\pm$7.74} & +2.88 & +1.17 \\
 & Overall AUROC & 62.16$\pm$5.85 & 64.44$\pm$5.53 & \textbf{66.46$\pm$5.35} & +4.29 & +2.02 \\
 & Unseen AUPR & 82.28$\pm$3.41 & 84.57$\pm$2.88 & \textbf{86.57$\pm$2.90} & +4.28 & +2.00 \\
 & Seen AUPR & 62.55$\pm$6.16 & 63.98$\pm$6.87 & \textbf{65.95$\pm$7.01} & +3.40 & +1.98 \\
 & Overall AUPR & 85.57$\pm$2.53 & 87.68$\pm$2.29 & \textbf{89.56$\pm$2.22} & +3.99 & +1.88 \\
\bottomrule
\end{tabular}%
}
\end{table*}

\begin{figure*}[tb]
    \centering
    \includegraphics[width=0.70\linewidth]{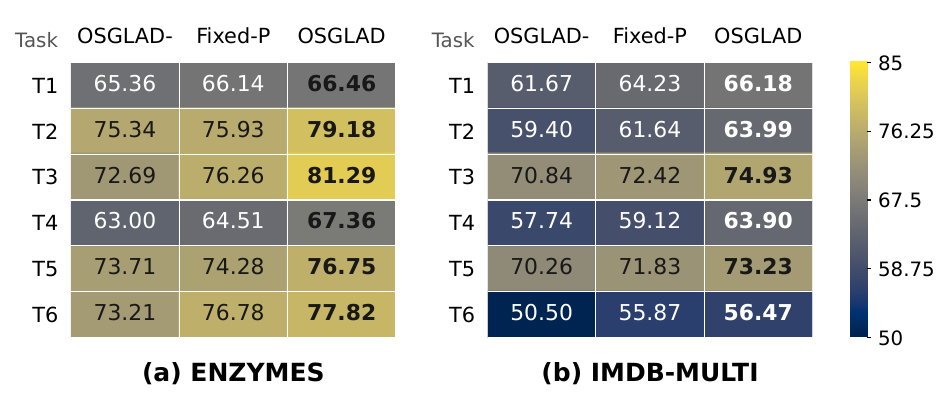}
    \caption{Open-set task-level ablation in unseen AUROC (\%) on (a) ENZYMES and (b) IMDB-MULTI. Each cell shows the mean unseen AUROC (\%) across five runs. The columns compare mean pooling (OSGLAD-), prototype attention pooling with fixed pooling prototypes (Fixed-P), and the full model with dynamic prototype updating (OSGLAD). Bold values indicate the highest mean within each task.}
    \label{fig:ablation_open_set}
\end{figure*}

Table~\ref{tab:ablation} reports the results averaged across six tasks for each open-set dataset, with $\Delta_{\mathrm{Total}}$ and $\Delta_{\mathrm{Update}}$ denoting the gains of OSGLAD over OSGLAD- and Fixed-P, respectively, in percentage points calculated before rounding. Fixed-P outperforms OSGLAD- across all reported metrics, and periodic prototype updates yield further improvements. Specifically, OSGLAD improves unseen AUROC over Fixed-P by 2.49 and 2.27 percentage points on ENZYMES and IMDB-MULTI, respectively, with corresponding unseen AUPR gains of 2.74 and 2.00 points. Compared with OSGLAD-, the total gains are 4.26--4.71 points in unseen AUROC and 3.30--4.28 points in unseen AUPR. Seen and overall metrics also improve consistently. Figure~\ref{fig:ablation_open_set} further shows that OSGLAD achieves the highest mean unseen AUROC on all 12 open-set tasks, followed by Fixed-P and OSGLAD-.

The closed-set ablations exhibit a similar pattern (Appendix~\ref{app:experiments}). OSGLAD achieves the highest mean AUROC and AUPR among the three variants on all 12 datasets, improving over Fixed-P by 0.96--3.22 and 0.97--2.99 percentage points, respectively. Similar trends are observed in the mean AUROC results for individual closed-set tasks.

\subsection{Hyperparameter Sensitivity Analysis}
\label{subsec:hyperparameter_sensitivity}

\begin{figure*}[tb]
    \centering
    \includegraphics[width=0.70\linewidth]{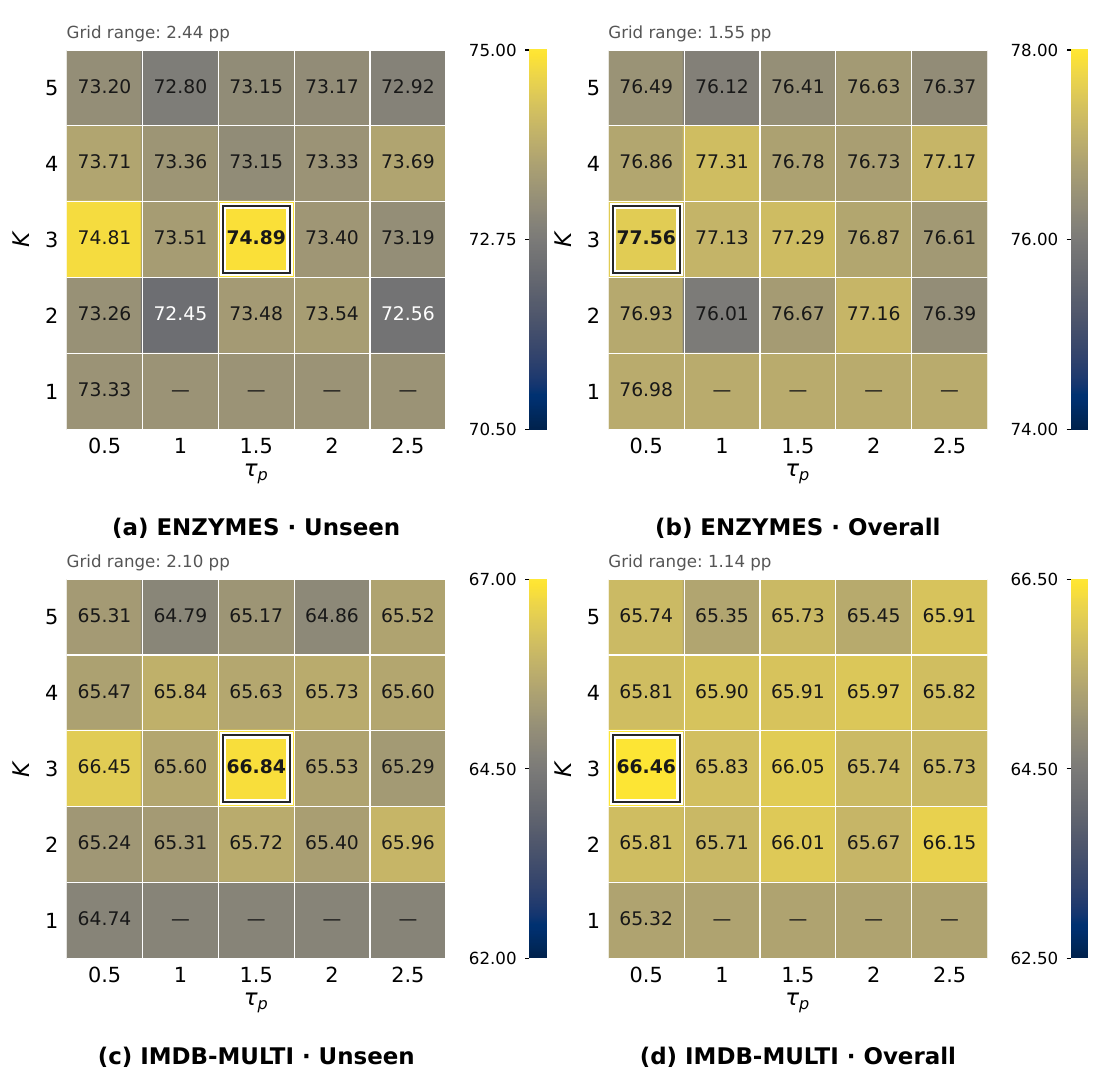}
    \caption{Open-set hyperparameter sensitivity in unseen and overall AUROC (\%) on ENZYMES and IMDB-MULTI. Each cell averages five-seed task means over the six tasks of the corresponding dataset. Bold, outlined cells mark the highest mean within each panel. At $K=1$, $\tau_p$ is inactive: the result is displayed at $\tau_p=0.5$, and dashes denote omitted equivalent configurations. Grid range denotes the maximum minus minimum mean AUROC in percentage points; color scales are panel-specific.}
    \label{fig:sensitivity_open_set}
\end{figure*}

\begin{figure*}[tb]
    \centering
    \includegraphics[width=\linewidth]{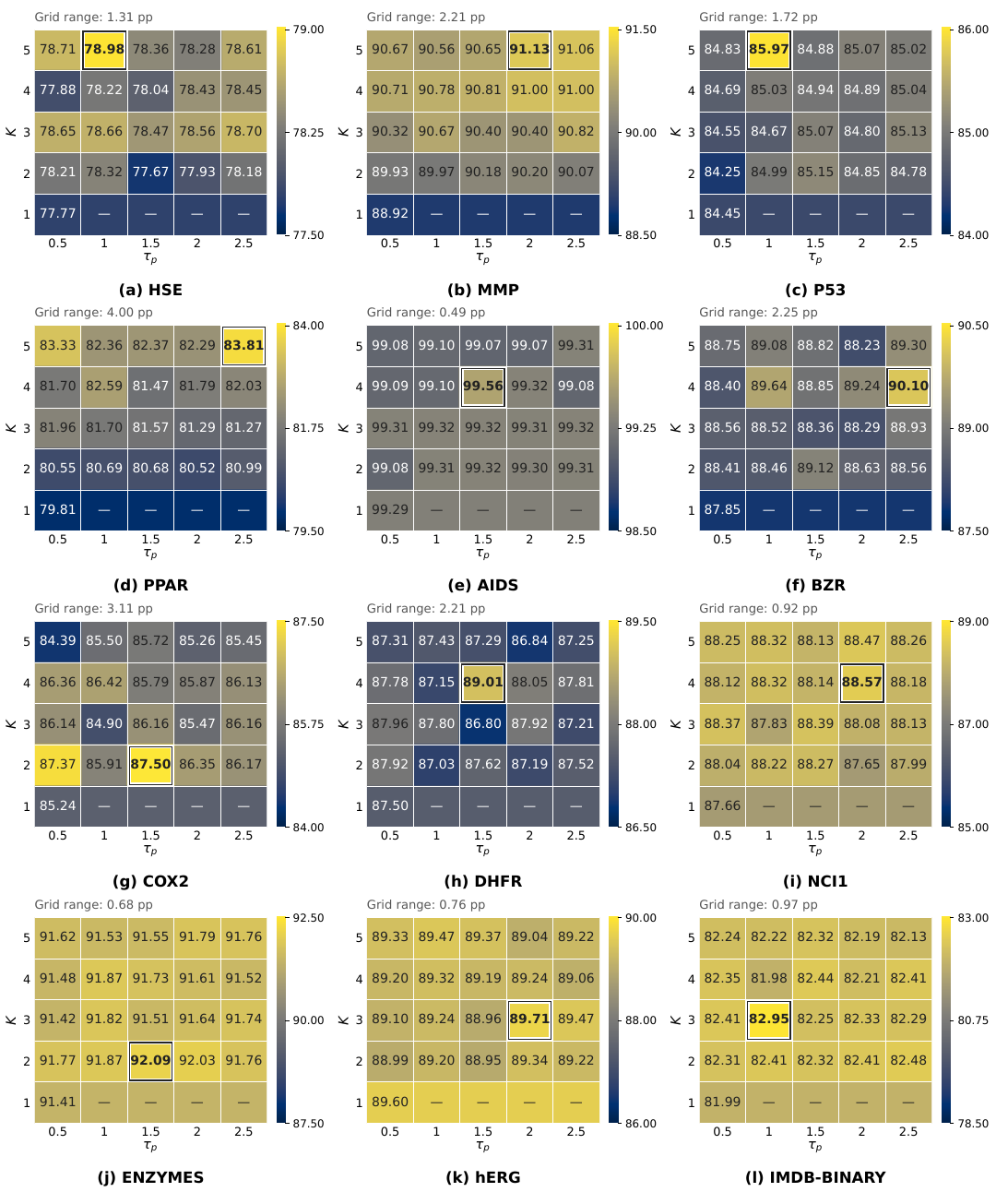}
    \caption{Closed-set hyperparameter sensitivity in dataset-level AUROC (\%) across 12 datasets. Each cell aggregates task-level means from five seeds per configuration. Bold, outlined cells mark the highest mean within each dataset. For $K=1$, the temperature-independent result is displayed at $\tau_p=0.5$; dashes denote omitted equivalent configurations. Grid ranges are in percentage points. Each panel uses its own color scale, so numerical values and grid ranges, rather than color contrast across panels, quantify sensitivity.}
    \label{fig:sensitivity_closed_set}
\end{figure*}

We analyze the sensitivity of OSGLAD to the number of prototypes $K$ and the assignment temperature $\tau_p$ under both open-set and closed-set protocols, as shown in Figures~\ref{fig:sensitivity_open_set} and~\ref{fig:sensitivity_closed_set}.
We vary $K\in\{1,2,3,4,5\}$ and $\tau_p\in\{0.5,1.0,1.5,2.0,2.5\}$, keeping the other hyperparameters and data partitions fixed within each sweep. For each configuration, we average AUROC across five seeds within a task and weight the task means equally within each dataset. Under the open-set protocol, the held-out anomaly class enters only the test set. At $K=1$, Eq.~\eqref{eq:prototype_weight} gives $\pi_{i,1}=1$ for every graph, so $\tau_p$ has no effect. We display this configuration once, in the $\tau_p=0.5$ column. Each panel therefore covers 21 distinct settings. The outlined cells identify the largest mean observed in each sweep.

Across the 21 settings, mean unseen AUROC ranges from 72.45 to 74.89 on ENZYMES and from 64.74 to 66.84 on IMDB-MULTI (Figure~\ref{fig:sensitivity_open_set}). The corresponding overall AUROC ranges are 76.01--77.56 and 65.32--66.46. OSGLAD outperforms the strongest external baseline on both metrics across all tested configurations, with minimum unseen AUROC margins of 1.67 and 2.58 percentage points on ENZYMES and IMDB-MULTI, respectively (Table~\ref{tab:open_set_dataset}). On both datasets the largest unseen AUROC occurs at $(K,\tau_p)=(3,1.5)$, while the largest overall AUROC occurs at $(3,0.5)$.

In the closed-set sweeps, the difference between the largest and smallest mean AUROC ranges from 0.49 to 4.00 percentage points across the 12 datasets (Figure~\ref{fig:sensitivity_closed_set}). AIDS, ENZYMES, and hERG span just 0.49, 0.68, and 0.76 points, respectively. PPAR and MMP span 4.00 and 2.21 points. The highest observed mean occurs at $K=3$ for hERG and at $K=5$ for PPAR and MMP, illustrating how the effect of the number of prototypes varies by dataset.

\section{Discussion}
\label{sec:discussion}

\noindent\textbf{Generalization to held-out classes.} A detector trained on known anomalies can miss a new anomaly that lacks the features those classes have in common. To reduce this reliance on seen anomalies, OSGLAD models normal graph patterns and assigns higher anomaly scores to graphs with lower maximum similarity to the learned normal references. However, performance gains vary across evaluation metrics and held-out classes. On ENZYMES T5, for example, OSGLAD outperforms the strongest baseline by 0.72 percentage points in unseen AUROC but underperforms it by 1.81 points in unseen AUPR (Figure~\ref{fig:open_set_task_deltas}). This illustrates that improvements in AUROC do not necessarily translate into improvements in AUPR for a given held-out class.

\noindent\textbf{What the prototype updates contribute.} As the encoder changes during training, the embeddings of normal graphs may shift in the representation space, potentially making the initial pooling prototypes less representative of the evolving embeddings. Fixed-P retains the original cluster centers, whereas OSGLAD periodically updates them through reclustering. The full model achieves higher mean unseen AUROC than Fixed-P on all 12 open-set tasks, supporting the effectiveness of periodic prototype updates. Furthermore, both prototype attention variants outperform global mean pooling in the aggregate open-set results, demonstrating the benefit of incorporating prototype-guided attention into graph representation learning. Together, these findings indicate that prototype attention pooling and periodic prototype updates contribute to improved detection of unseen anomaly classes.

\noindent\textbf{How many references are useful?} The number of prototypes $K$ controls the diversity of the normal patterns represented in prototype attention pooling. While $K=1$ provides a shared prototype context, larger values allow the model to capture more diverse normal patterns. However, increasing $K$ also increases the number of trainable references in the cosine head, without necessarily improving detection performance. The open-set results show that OSGLAD consistently outperforms the strongest external baseline in mean AUROC across all tested configurations, whereas the closed-set results indicate that the optimal number of prototypes varies across datasets.

\noindent\textbf{Scope and computational cost.}
The current evaluation focuses on detecting held-out anomaly classes on moderate-scale benchmark datasets but does not explicitly examine anomalies that closely resemble normal patterns or changes in normal distributions over time. Generalization to larger and dynamically evolving graph datasets therefore remains an important direction for further investigation. Moreover, periodic prototype updates require re-encoding normal training graphs and performing clustering, introducing additional computational overhead. Future work will explore more efficient prototype update strategies, such as longer refresh intervals and mini-batch clustering, to reduce this overhead while maintaining detection performance.

\section{Conclusion}
\label{sec:conclusion}

OSGLAD uses labeled normal graphs and seen anomalies to train a detector for both known and held-out anomaly classes. Its pooling prototypes summarize normal training graphs and guide the aggregation of node embeddings. A separate set of trainable references is initialized from those prototypes. A graph receives a higher anomaly score when even its best-matching reference has low cosine similarity.

On both open-set benchmarks, OSGLAD achieves the highest mean unseen AUROC and AUPR among the methods compared. Under closed-set evaluation, it leads in AUROC on 11 of 12 datasets and in AUPR on eight. Refreshing the pooling prototypes improves on keeping them fixed, including on the held-out anomaly classes. Evaluating this approach on evolving graph collections would test how well that benefit carries over when normal patterns shift and prototype updates become more costly.

\appendix
\setcounter{table}{0}
\renewcommand{\thetable}{A.\arabic{table}}
\renewcommand{\theHtable}{appendix.A.\arabic{table}}
\setcounter{figure}{0}
\renewcommand{\thefigure}{A.\arabic{figure}}
\renewcommand{\theHfigure}{appendix.A.\arabic{figure}}

\section{Additional Experimental Results}
\label{app:experiments}

\begin{figure*}[tb]
    \centering
    \includegraphics[width=0.82\linewidth]{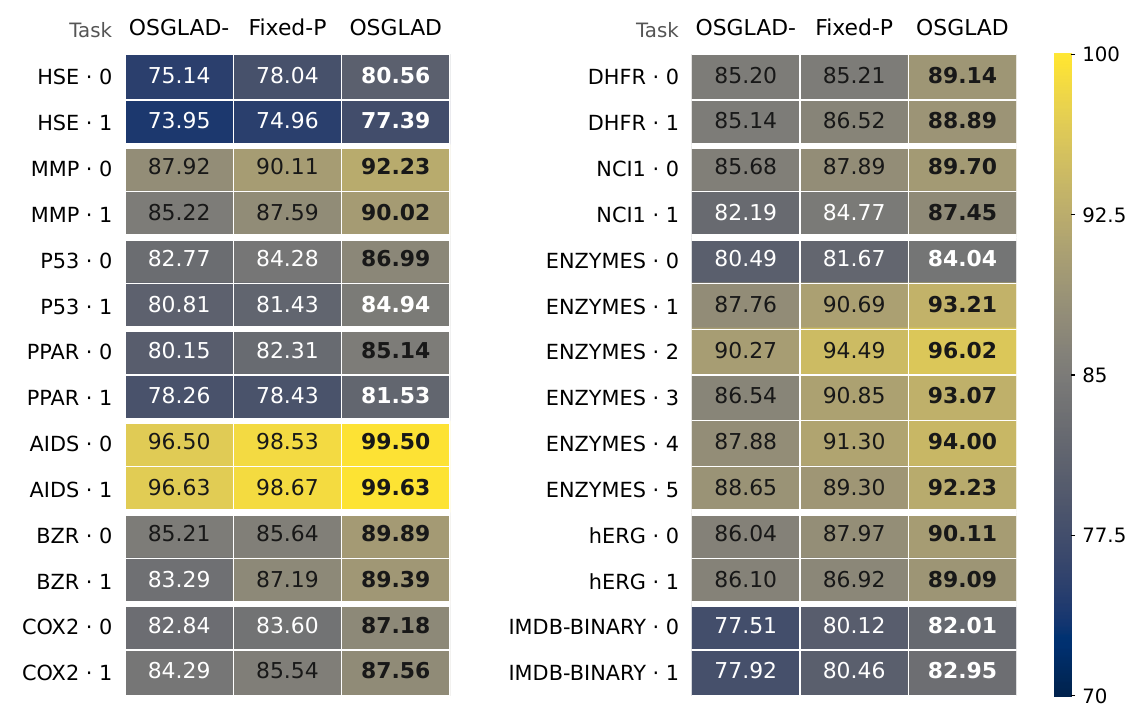}
    \caption{Closed-set task-level ablation in AUROC. Each cell shows the mean AUROC across five runs for OSGLAD-, Fixed-P, or OSGLAD. Bold values indicate the highest mean within each task. These task-level means complement the dataset-level AUROC and AUPR results in Table~\ref{tab:closed_set_ablation}.}
    \label{fig:ablation_closed_set}
\end{figure*}

Tables~\ref{tab:closed_set_task_auroc_appendix} and~\ref{tab:closed_set_task_aupr_appendix} give closed-set results for each anomaly-class assignment. Tables~\ref{tab:open_set_task_auroc_appendix} and~\ref{tab:open_set_task_aupr_appendix} report open-set task-level AUROC and unseen AUPR, respectively. For the three variants defined in Section~\ref{subsec:ablation_study}, Table~\ref{tab:closed_set_ablation} summarizes closed-set ablations by dataset and Figure~\ref{fig:ablation_closed_set} gives the AUROC for each task.

\begin{table*}[!t]
\centering
\scriptsize
\caption{Full closed-set task-level AUROC results. The ``Anomaly Label'' column identifies the class treated as anomalous in each task.}
\label{tab:closed_set_task_auroc_appendix}
\tablelayout
\resizebox{\textwidth}{!}{%
\begin{tabular}{lcccccccc}
\toprule
Dataset & Anomaly Label & GLADST\cite{RefGLADST} & GLADST+\cite{RefGLADST} & IGAD-CF\cite{RefIGADCF} & IGAD-CF+\cite{RefIGADCF} & GADTrans\cite{yang2025learning} & GADTrans+\cite{yang2025learning} & OSGLAD \\
\midrule
HSE & 0 & 53.29$\pm$2.00 & 67.18$\pm$1.83 & 55.98$\pm$1.59 & 66.35$\pm$1.43 & \underline{78.20$\pm$0.68} & -- & \textbf{80.56$\pm$0.62} \\
HSE & 1 & 56.68$\pm$1.37 & 66.67$\pm$0.76 & 57.29$\pm$1.25 & 65.15$\pm$3.28 & \underline{77.30$\pm$0.49} & -- & \textbf{77.39$\pm$0.57} \\
MMP & 0 & 62.93$\pm$3.43 & 71.36$\pm$0.90 & 69.48$\pm$0.82 & 75.97$\pm$0.78 & \underline{89.54$\pm$0.19} & -- & \textbf{92.23$\pm$0.18} \\
MMP & 1 & 62.03$\pm$2.83 & 71.64$\pm$0.83 & 69.64$\pm$0.24 & 76.66$\pm$1.12 & \underline{89.72$\pm$0.33} & -- & \textbf{90.02$\pm$0.29} \\
P53 & 0 & 73.38$\pm$1.70 & 64.22$\pm$0.75 & 63.03$\pm$3.74 & 65.69$\pm$2.08 & \underline{85.78$\pm$0.37} & -- & \textbf{86.99$\pm$0.35} \\
P53 & 1 & 73.84$\pm$1.54 & 64.95$\pm$0.64 & 64.99$\pm$0.96 & 64.75$\pm$4.35 & \textbf{85.75$\pm$0.49} & -- & \underline{84.94$\pm$0.58} \\
PPAR & 0 & 60.12$\pm$1.83 & 66.44$\pm$0.79 & 61.13$\pm$1.96 & 58.43$\pm$1.60 & \underline{83.49$\pm$0.77} & -- & \textbf{85.14$\pm$0.64} \\
PPAR & 1 & 59.73$\pm$2.95 & 66.19$\pm$1.43 & 60.90$\pm$1.24 & 56.84$\pm$3.93 & \underline{77.11$\pm$2.20} & -- & \textbf{81.53$\pm$1.66} \\
AIDS & 0 & 78.41$\pm$4.78 & 86.52$\pm$5.20 & \textbf{99.71$\pm$0.03} & 97.69$\pm$4.01 & 97.73$\pm$0.14 & 98.74$\pm$0.03 & \underline{99.50$\pm$0.04} \\
AIDS & 1 & 77.31$\pm$5.10 & 86.00$\pm$4.96 & \textbf{99.67$\pm$0.05} & 97.52$\pm$4.02 & 97.74$\pm$0.14 & 98.68$\pm$0.04 & \underline{99.63$\pm$0.05} \\
BZR & 0 & 79.78$\pm$0.40 & 83.01$\pm$0.99 & 86.17$\pm$0.51 & 78.88$\pm$0.65 & \underline{87.98$\pm$0.70} & 87.94$\pm$0.93 & \textbf{89.89$\pm$1.09} \\
BZR & 1 & 80.18$\pm$0.84 & 83.46$\pm$0.36 & 85.65$\pm$0.58 & 80.10$\pm$1.25 & \underline{88.74$\pm$1.32} & 87.97$\pm$0.72 & \textbf{89.39$\pm$0.70} \\
COX2 & 0 & 69.44$\pm$0.72 & 74.83$\pm$0.96 & 74.59$\pm$1.87 & 74.05$\pm$0.95 & 83.92$\pm$1.21 & \underline{85.79$\pm$1.01} & \textbf{87.18$\pm$0.97} \\
COX2 & 1 & 70.66$\pm$0.71 & 75.21$\pm$0.83 & 73.95$\pm$1.67 & 74.81$\pm$2.60 & 84.26$\pm$1.11 & \underline{85.49$\pm$1.18} & \textbf{87.56$\pm$0.90} \\
DHFR & 0 & 78.12$\pm$0.63 & 80.44$\pm$0.86 & 84.86$\pm$0.61 & 75.22$\pm$0.88 & \underline{88.15$\pm$0.29} & 84.70$\pm$0.55 & \textbf{89.14$\pm$0.74} \\
DHFR & 1 & 78.41$\pm$0.92 & 80.82$\pm$0.51 & 84.52$\pm$0.53 & 74.46$\pm$0.93 & \underline{88.36$\pm$0.39} & 84.59$\pm$1.22 & \textbf{88.89$\pm$0.39} \\
NCI1 & 0 & 63.26$\pm$3.88 & 75.85$\pm$1.17 & 69.68$\pm$1.82 & 68.41$\pm$1.30 & \underline{85.31$\pm$0.30} & -- & \textbf{89.70$\pm$0.23} \\
NCI1 & 1 & 62.87$\pm$3.56 & 76.28$\pm$2.01 & 69.12$\pm$1.04 & 70.61$\pm$2.29 & \underline{85.38$\pm$0.28} & -- & \textbf{87.45$\pm$0.47} \\
ENZYMES & 0 & 57.58$\pm$3.60 & 59.63$\pm$1.96 & 66.72$\pm$1.80 & 65.66$\pm$3.93 & 80.16$\pm$0.51 & \underline{80.47$\pm$1.49} & \textbf{84.04$\pm$1.34} \\
ENZYMES & 1 & 71.58$\pm$2.16 & 72.89$\pm$2.47 & 75.78$\pm$2.04 & 77.18$\pm$2.96 & 84.93$\pm$1.69 & \underline{87.95$\pm$0.72} & \textbf{93.21$\pm$1.26} \\
ENZYMES & 2 & 75.69$\pm$0.93 & 75.85$\pm$1.69 & 80.24$\pm$1.72 & 74.90$\pm$4.84 & 88.99$\pm$0.91 & \underline{93.08$\pm$0.66} & \textbf{96.02$\pm$0.99} \\
ENZYMES & 3 & 63.43$\pm$2.41 & 62.18$\pm$2.47 & 78.22$\pm$1.78 & 74.64$\pm$1.63 & 84.62$\pm$0.72 & \underline{87.56$\pm$0.96} & \textbf{93.07$\pm$0.48} \\
ENZYMES & 4 & 75.06$\pm$1.62 & 76.29$\pm$1.42 & 76.84$\pm$1.61 & 73.80$\pm$1.54 & 81.43$\pm$1.38 & \underline{88.66$\pm$0.75} & \textbf{94.00$\pm$0.82} \\
ENZYMES & 5 & 77.61$\pm$2.07 & 78.48$\pm$1.16 & 84.26$\pm$1.25 & 72.05$\pm$3.18 & 86.05$\pm$0.35 & \underline{89.18$\pm$0.81} & \textbf{92.23$\pm$1.38} \\
hERG & 0 & 77.83$\pm$0.35 & 81.97$\pm$0.54 & 74.49$\pm$0.72 & 81.82$\pm$1.30 & 82.18$\pm$0.65 & \underline{86.34$\pm$0.36} & \textbf{90.11$\pm$0.46} \\
hERG & 1 & 77.96$\pm$0.26 & 82.24$\pm$0.65 & 73.70$\pm$1.39 & 81.74$\pm$1.56 & 82.54$\pm$0.68 & \underline{85.85$\pm$0.38} & \textbf{89.09$\pm$0.61} \\
IMDB-BINARY & 0 & 56.58$\pm$1.77 & -- & 70.65$\pm$0.86 & 59.69$\pm$3.35 & \underline{78.95$\pm$0.28} & -- & \textbf{82.01$\pm$0.29} \\
IMDB-BINARY & 1 & 55.63$\pm$2.41 & -- & 69.42$\pm$1.20 & 58.82$\pm$4.17 & \underline{78.80$\pm$0.23} & -- & \textbf{82.95$\pm$0.22} \\
\bottomrule
\end{tabular}%
}
\end{table*}

\begin{table*}[!t]
\centering
\scriptsize
\caption{Full closed-set task-level AUPR results. The ``Label'' column identifies the anomalous class, which is treated as the positive class for AUPR.}
\label{tab:closed_set_task_aupr_appendix}
\tablelayout
\resizebox{\textwidth}{!}{%
\begin{tabular}{lcccccccc}
\toprule
Dataset & Label & GLADST\cite{RefGLADST} & GLADST+\cite{RefGLADST} & IGAD-CF\cite{RefIGADCF} & IGAD-CF+\cite{RefIGADCF} & GADTrans\cite{yang2025learning} & GADTrans+\cite{yang2025learning} & OSGLAD \\
\midrule
HSE & 0 & 95.53$\pm$0.24 & 96.95$\pm$0.21 & 95.55$\pm$0.28 & 96.74$\pm$0.24 & \underline{96.98$\pm$0.12} & -- & \textbf{98.62$\pm$0.06} \\
HSE & 1 & 6.77$\pm$0.42 & 16.49$\pm$0.89 & 6.84$\pm$0.46 & 11.63$\pm$2.54 & \textbf{33.39$\pm$2.23} & -- & \underline{30.76$\pm$0.85} \\
MMP & 0 & 89.51$\pm$1.37 & 92.45$\pm$0.24 & 92.35$\pm$0.24 & 94.16$\pm$0.27 & \underline{96.65$\pm$0.10} & -- & \textbf{98.33$\pm$0.04} \\
MMP & 1 & 22.67$\pm$1.18 & 30.50$\pm$0.97 & 26.87$\pm$0.60 & 38.86$\pm$1.18 & \textbf{69.15$\pm$0.80} & -- & \underline{62.35$\pm$0.74} \\
P53 & 0 & 97.47$\pm$0.19 & 96.09$\pm$0.14 & 95.63$\pm$0.79 & 96.18$\pm$0.46 & \underline{97.73$\pm$0.08} & -- & \textbf{99.06$\pm$0.08} \\
P53 & 1 & 16.28$\pm$1.78 & 12.63$\pm$0.81 & 10.87$\pm$0.91 & 11.62$\pm$1.14 & \textbf{43.15$\pm$0.92} & -- & \underline{32.46$\pm$1.27} \\
PPAR & 0 & 97.93$\pm$0.21 & \underline{98.34$\pm$0.09} & 97.90$\pm$0.09 & 97.73$\pm$0.15 & 98.31$\pm$0.05 & -- & \textbf{99.24$\pm$0.03} \\
PPAR & 1 & 4.85$\pm$0.63 & 12.77$\pm$0.86 & 4.62$\pm$0.31 & 3.80$\pm$0.51 & \underline{23.39$\pm$2.41} & -- & \textbf{27.42$\pm$3.03} \\
AIDS & 0 & 53.93$\pm$10.01 & 73.58$\pm$10.06 & \textbf{99.60$\pm$0.02} & 96.41$\pm$6.41 & 96.01$\pm$0.27 & 98.37$\pm$0.08 & \underline{98.89$\pm$0.12} \\
AIDS & 1 & 92.33$\pm$1.60 & 95.10$\pm$1.74 & \underline{99.85$\pm$0.02} & 98.96$\pm$1.61 & 98.55$\pm$0.10 & 98.91$\pm$0.01 & \textbf{99.89$\pm$0.02} \\
BZR & 0 & 93.49$\pm$0.17 & 94.55$\pm$0.30 & 94.96$\pm$0.45 & 92.58$\pm$0.42 & 95.35$\pm$0.57 & \underline{95.54$\pm$0.48} & \textbf{97.24$\pm$0.36} \\
BZR & 1 & 58.91$\pm$1.95 & 63.41$\pm$1.77 & 70.71$\pm$1.43 & 63.41$\pm$1.98 & 70.16$\pm$2.58 & \underline{70.84$\pm$2.12} & \textbf{73.11$\pm$1.79} \\
COX2 & 0 & 88.68$\pm$0.40 & 90.92$\pm$0.74 & 91.05$\pm$0.55 & 89.56$\pm$0.69 & 94.02$\pm$0.48 & \underline{94.84$\pm$0.40} & \textbf{96.18$\pm$0.51} \\
COX2 & 1 & 42.66$\pm$2.50 & 48.22$\pm$0.77 & 46.17$\pm$3.90 & 53.72$\pm$3.14 & \underline{66.09$\pm$0.81} & 64.20$\pm$2.11 & \textbf{68.54$\pm$2.59} \\
DHFR & 0 & 70.96$\pm$1.27 & 74.26$\pm$1.31 & 78.89$\pm$1.35 & 63.64$\pm$2.03 & \underline{82.16$\pm$1.24} & 80.26$\pm$1.03 & \textbf{84.31$\pm$1.47} \\
DHFR & 1 & 83.24$\pm$1.19 & 85.16$\pm$0.76 & 89.14$\pm$0.41 & 82.26$\pm$0.54 & \underline{91.36$\pm$0.63} & 87.88$\pm$0.98 & \textbf{91.63$\pm$0.43} \\
NCI1 & 0 & 61.95$\pm$3.90 & 72.25$\pm$1.23 & 66.62$\pm$2.18 & 66.06$\pm$1.48 & \underline{84.34$\pm$0.14} & -- & \textbf{87.81$\pm$0.23} \\
NCI1 & 1 & 61.99$\pm$2.75 & 76.21$\pm$1.25 & 70.73$\pm$1.19 & 70.61$\pm$2.57 & \underline{84.35$\pm$0.35} & -- & \textbf{86.24$\pm$0.67} \\
ENZYMES & 0 & 25.88$\pm$2.15 & 28.77$\pm$5.00 & 36.14$\pm$0.81 & 37.27$\pm$4.93 & 48.44$\pm$1.73 & \underline{54.76$\pm$2.35} & \textbf{59.61$\pm$2.10} \\
ENZYMES & 1 & 46.15$\pm$1.47 & 45.23$\pm$2.68 & 52.43$\pm$2.36 & 45.44$\pm$4.15 & 59.89$\pm$4.26 & \underline{66.41$\pm$3.42} & \textbf{76.97$\pm$4.55} \\
ENZYMES & 2 & 45.02$\pm$2.30 & 44.86$\pm$3.17 & 55.78$\pm$3.32 & 50.47$\pm$8.40 & 70.04$\pm$2.54 & \underline{82.05$\pm$1.63} & \textbf{84.56$\pm$2.53} \\
ENZYMES & 3 & 29.22$\pm$2.93 & 28.24$\pm$3.17 & 49.63$\pm$3.27 & 42.34$\pm$1.94 & 62.08$\pm$2.57 & \underline{67.85$\pm$3.22} & \textbf{76.61$\pm$3.07} \\
ENZYMES & 4 & 42.08$\pm$2.59 & 45.61$\pm$4.08 & 46.62$\pm$2.00 & 43.78$\pm$3.70 & 53.83$\pm$2.73 & \underline{66.88$\pm$1.68} & \textbf{79.31$\pm$2.14} \\
ENZYMES & 5 & 42.73$\pm$1.40 & 42.75$\pm$0.97 & 59.27$\pm$2.60 & 37.59$\pm$3.34 & 64.75$\pm$1.81 & \underline{67.40$\pm$1.01} & \textbf{69.01$\pm$1.20} \\
hERG & 0 & 68.36$\pm$0.87 & 73.39$\pm$0.84 & 64.26$\pm$1.24 & 71.83$\pm$1.08 & 72.30$\pm$1.07 & \underline{76.19$\pm$1.32} & \textbf{79.69$\pm$0.99} \\
hERG & 1 & 86.23$\pm$0.28 & 89.01$\pm$0.56 & 82.86$\pm$1.18 & 89.33$\pm$1.11 & 89.38$\pm$0.81 & \underline{91.99$\pm$0.61} & \textbf{95.17$\pm$0.61} \\
IMDB-BINARY & 0 & 56.57$\pm$1.49 & -- & 71.41$\pm$1.17 & 59.40$\pm$2.79 & \underline{78.26$\pm$0.59} & -- & \textbf{80.31$\pm$0.45} \\
IMDB-BINARY & 1 & 55.48$\pm$1.84 & -- & 68.88$\pm$1.47 & 58.91$\pm$3.74 & \underline{80.39$\pm$0.42} & -- & \textbf{83.87$\pm$0.17} \\
\bottomrule
\end{tabular}%
}
\end{table*}

\begin{table*}[!t]
\centering
\scriptsize
\caption{Full open-set task-level AUROC results.}
\label{tab:open_set_task_auroc_appendix}
\tablelayout
\resizebox{\textwidth}{!}{%
\begin{tabular}{lclccccccc}
\toprule
Dataset & Task ID & Metric & GLADST\cite{RefGLADST} & GLADST+\cite{RefGLADST} & IGAD-CF\cite{RefIGADCF} & IGAD-CF+\cite{RefIGADCF} & GADTrans\cite{yang2025learning} & GADTrans+\cite{yang2025learning} & OSGLAD \\
\midrule
ENZYMES & T1 & Unseen AUROC & 63.34$\pm$3.60 & 64.00$\pm$2.79 & 61.29$\pm$2.74 & 62.02$\pm$5.55 & \textbf{67.66$\pm$2.97} & 62.61$\pm$1.96 & \underline{66.46$\pm$1.27} \\
ENZYMES & T1 & Seen AUROC & 72.78$\pm$0.63 & 73.04$\pm$3.36 & 74.26$\pm$5.35 & 81.08$\pm$3.05 & 77.54$\pm$4.24 & \underline{81.63$\pm$1.36} & \textbf{84.62$\pm$3.88} \\
ENZYMES & T1 & Overall AUROC & 66.88$\pm$2.21 & 67.39$\pm$2.36 & 66.15$\pm$2.91 & 69.17$\pm$4.58 & \underline{71.37$\pm$3.08} & 69.74$\pm$1.60 & \textbf{73.27$\pm$1.75} \\
ENZYMES & T2 & Unseen AUROC & 74.03$\pm$3.37 & 77.77$\pm$2.83 & 64.54$\pm$3.91 & 66.63$\pm$3.97 & 74.16$\pm$3.81 & \underline{78.03$\pm$1.29} & \textbf{79.18$\pm$4.15} \\
ENZYMES & T2 & Seen AUROC & 68.94$\pm$1.78 & 69.35$\pm$1.75 & 71.57$\pm$11.75 & 65.83$\pm$8.85 & 76.62$\pm$3.53 & \underline{79.07$\pm$2.59} & \textbf{79.16$\pm$4.89} \\
ENZYMES & T2 & Overall AUROC & 72.12$\pm$1.98 & 74.61$\pm$2.04 & 67.18$\pm$6.12 & 66.33$\pm$5.71 & 75.08$\pm$3.10 & \underline{78.42$\pm$1.28} & \textbf{79.17$\pm$3.08} \\
ENZYMES & T3 & Unseen AUROC & 62.52$\pm$4.88 & 62.48$\pm$3.27 & 66.90$\pm$6.11 & 69.35$\pm$3.53 & 64.46$\pm$2.19 & \underline{76.72$\pm$2.39} & \textbf{81.29$\pm$4.23} \\
ENZYMES & T3 & Seen AUROC & 65.66$\pm$1.67 & 71.09$\pm$3.66 & 66.49$\pm$2.99 & \textbf{77.81$\pm$4.89} & 70.89$\pm$5.35 & \underline{75.71$\pm$1.25} & 75.16$\pm$5.69 \\
ENZYMES & T3 & Overall AUROC & 63.70$\pm$2.91 & 65.71$\pm$2.45 & 66.75$\pm$2.91 & 72.52$\pm$3.90 & 66.87$\pm$3.12 & \underline{76.34$\pm$1.17} & \textbf{78.99$\pm$3.67} \\
ENZYMES & T4 & Unseen AUROC & 54.52$\pm$3.33 & 55.86$\pm$2.82 & 54.95$\pm$5.59 & 59.34$\pm$4.02 & 61.52$\pm$1.69 & \underline{64.60$\pm$2.89} & \textbf{67.36$\pm$1.93} \\
ENZYMES & T4 & Seen AUROC & 73.19$\pm$5.18 & 76.73$\pm$2.51 & 75.88$\pm$2.44 & 79.30$\pm$7.87 & 79.40$\pm$3.02 & \underline{80.20$\pm$4.30} & \textbf{84.33$\pm$4.68} \\
ENZYMES & T4 & Overall AUROC & 61.52$\pm$3.65 & 63.69$\pm$2.17 & 62.80$\pm$3.48 & 66.83$\pm$2.93 & 68.23$\pm$0.70 & \underline{70.45$\pm$2.00} & \textbf{73.72$\pm$2.02} \\
ENZYMES & T5 & Unseen AUROC & \underline{76.03$\pm$3.07} & 75.74$\pm$7.75 & 59.74$\pm$5.31 & 62.59$\pm$4.65 & 66.86$\pm$3.54 & 71.15$\pm$1.14 & \textbf{76.75$\pm$2.80} \\
ENZYMES & T5 & Seen AUROC & 70.81$\pm$1.83 & 71.30$\pm$4.87 & 72.59$\pm$4.32 & 72.99$\pm$7.59 & 76.23$\pm$1.46 & \underline{79.26$\pm$4.59} & \textbf{84.76$\pm$3.18} \\
ENZYMES & T5 & Overall AUROC & 74.07$\pm$2.08 & 74.08$\pm$4.26 & 64.56$\pm$3.99 & 66.49$\pm$5.22 & 70.37$\pm$2.59 & \underline{74.19$\pm$1.29} & \textbf{79.75$\pm$2.08} \\
ENZYMES & T6 & Unseen AUROC & \underline{73.02$\pm$2.23} & 70.02$\pm$3.90 & 56.04$\pm$2.20 & 67.71$\pm$3.93 & 63.55$\pm$4.31 & 71.57$\pm$3.87 & \textbf{77.82$\pm$1.79} \\
ENZYMES & T6 & Seen AUROC & 77.10$\pm$3.21 & 76.13$\pm$3.46 & 73.59$\pm$4.90 & 72.53$\pm$4.70 & 72.32$\pm$1.76 & \textbf{85.18$\pm$0.92} & \underline{84.90$\pm$4.62} \\
ENZYMES & T6 & Overall AUROC & 74.55$\pm$2.17 & 72.31$\pm$2.11 & 62.62$\pm$2.30 & 69.52$\pm$3.83 & 66.84$\pm$3.25 & \underline{76.67$\pm$2.20} & \textbf{80.48$\pm$2.37} \\
IMDB-MULTI & T1 & Unseen AUROC & 59.82$\pm$5.62 & -- & 58.35$\pm$2.13 & 49.75$\pm$3.14 & \underline{63.21$\pm$0.74} & -- & \textbf{66.18$\pm$1.51} \\
IMDB-MULTI & T1 & Seen AUROC & 53.98$\pm$3.77 & -- & 66.16$\pm$2.16 & 55.65$\pm$3.80 & \underline{73.53$\pm$2.15} & -- & \textbf{76.46$\pm$2.69} \\
IMDB-MULTI & T1 & Overall AUROC & 58.47$\pm$3.95 & -- & 60.15$\pm$1.41 & 51.11$\pm$2.26 & \underline{65.59$\pm$0.91} & -- & \textbf{68.55$\pm$1.77} \\
IMDB-MULTI & T2 & Unseen AUROC & 54.74$\pm$6.00 & -- & 59.76$\pm$3.24 & 54.90$\pm$5.23 & \underline{61.27$\pm$1.80} & -- & \textbf{63.99$\pm$2.23} \\
IMDB-MULTI & T2 & Seen AUROC & 55.88$\pm$3.81 & -- & 67.46$\pm$1.53 & 54.54$\pm$1.91 & \underline{73.54$\pm$3.01} & -- & \textbf{75.35$\pm$3.20} \\
IMDB-MULTI & T2 & Overall AUROC & 55.00$\pm$4.54 & -- & 61.54$\pm$2.41 & 54.82$\pm$3.61 & \underline{64.10$\pm$2.01} & -- & \textbf{66.61$\pm$2.28} \\
IMDB-MULTI & T3 & Unseen AUROC & 60.58$\pm$2.43 & -- & 58.55$\pm$3.84 & 59.69$\pm$3.59 & \underline{73.02$\pm$0.90} & -- & \textbf{74.93$\pm$2.23} \\
IMDB-MULTI & T3 & Seen AUROC & 51.08$\pm$3.78 & -- & 62.48$\pm$2.05 & 56.69$\pm$4.93 & \underline{64.73$\pm$3.87} & -- & \textbf{66.60$\pm$2.38} \\
IMDB-MULTI & T3 & Overall AUROC & 58.39$\pm$2.66 & -- & 59.46$\pm$2.68 & 59.00$\pm$2.72 & \underline{71.11$\pm$1.09} & -- & \textbf{73.01$\pm$2.16} \\
IMDB-MULTI & T4 & Unseen AUROC & 47.94$\pm$4.06 & -- & 56.23$\pm$2.41 & \underline{63.54$\pm$6.80} & 52.49$\pm$1.22 & -- & \textbf{63.90$\pm$1.22} \\
IMDB-MULTI & T4 & Seen AUROC & 56.14$\pm$2.66 & -- & \textbf{64.55$\pm$1.24} & 53.26$\pm$0.51 & \underline{58.11$\pm$3.53} & -- & 54.06$\pm$3.20 \\
IMDB-MULTI & T4 & Overall AUROC & 49.83$\pm$2.95 & -- & 58.15$\pm$1.63 & \underline{61.17$\pm$5.16} & 53.79$\pm$1.15 & -- & \textbf{61.63$\pm$1.46} \\
IMDB-MULTI & T5 & Unseen AUROC & 55.42$\pm$6.29 & -- & 61.76$\pm$3.54 & 59.73$\pm$1.23 & \underline{69.98$\pm$3.70} & -- & \textbf{73.23$\pm$0.80} \\
IMDB-MULTI & T5 & Seen AUROC & 53.43$\pm$4.14 & -- & \underline{61.16$\pm$1.44} & 57.94$\pm$4.44 & 61.12$\pm$2.66 & -- & \textbf{64.83$\pm$1.51} \\
IMDB-MULTI & T5 & Overall AUROC & 54.96$\pm$4.09 & -- & 61.62$\pm$2.61 & 59.32$\pm$1.25 & \underline{67.94$\pm$3.21} & -- & \textbf{71.29$\pm$0.79} \\
IMDB-MULTI & T6 & Unseen AUROC & 49.64$\pm$6.84 & -- & \underline{53.73$\pm$2.42} & 49.71$\pm$7.78 & 53.00$\pm$2.28 & -- & \textbf{56.47$\pm$4.88} \\
IMDB-MULTI & T6 & Seen AUROC & 50.91$\pm$5.10 & -- & \underline{60.13$\pm$3.00} & 56.94$\pm$3.67 & 56.57$\pm$2.58 & -- & \textbf{61.53$\pm$3.56} \\
IMDB-MULTI & T6 & Overall AUROC & 49.93$\pm$4.46 & -- & \underline{55.21$\pm$2.38} & 51.38$\pm$5.73 & 53.82$\pm$1.80 & -- & \textbf{57.64$\pm$3.81} \\
\bottomrule
\end{tabular}%
}
\end{table*}

\begin{table*}[!t]
\centering
\scriptsize
\caption{Open-set task-level unseen AUPR results.}
\label{tab:open_set_task_aupr_appendix}
\tablelayout
\resizebox{\textwidth}{!}{%
\begin{tabular}{lclccccccc}
\toprule
Dataset & Task ID & Metric & GLADST\cite{RefGLADST} & GLADST+\cite{RefGLADST} & IGAD-CF\cite{RefIGADCF} & IGAD-CF+\cite{RefIGADCF} & GADTrans\cite{yang2025learning} & GADTrans+\cite{yang2025learning} & OSGLAD \\
\midrule
ENZYMES & T1 & Unseen AUPR & 65.99$\pm$4.14 & 65.56$\pm$2.38 & 64.73$\pm$1.57 & 66.83$\pm$4.70 & \textbf{67.90$\pm$3.62} & 64.19$\pm$2.61 & \underline{67.86$\pm$1.86} \\
ENZYMES & T2 & Unseen AUPR & 69.31$\pm$3.52 & 75.64$\pm$2.97 & 66.69$\pm$4.28 & 65.70$\pm$4.18 & 77.03$\pm$3.86 & \underline{78.22$\pm$3.13} & \textbf{79.40$\pm$4.37} \\
ENZYMES & T3 & Unseen AUPR & 63.98$\pm$4.63 & 63.70$\pm$6.18 & 68.88$\pm$4.67 & 68.07$\pm$3.99 & 66.12$\pm$3.52 & \underline{79.17$\pm$2.19} & \textbf{79.52$\pm$6.10} \\
ENZYMES & T4 & Unseen AUPR & 55.56$\pm$3.18 & 56.91$\pm$2.50 & 60.11$\pm$3.18 & 62.89$\pm$3.91 & 62.41$\pm$3.04 & \underline{65.45$\pm$2.54} & \textbf{70.34$\pm$4.15} \\
ENZYMES & T5 & Unseen AUPR & \textbf{77.40$\pm$2.62} & \underline{76.71$\pm$7.95} & 58.42$\pm$4.63 & 64.73$\pm$4.42 & 67.54$\pm$4.00 & 71.28$\pm$2.09 & 75.59$\pm$3.70 \\
ENZYMES & T6 & Unseen AUPR & 70.82$\pm$1.91 & 70.20$\pm$3.80 & 56.83$\pm$1.72 & 67.10$\pm$3.90 & 65.96$\pm$4.15 & \underline{71.49$\pm$3.51} & \textbf{76.31$\pm$3.18} \\
IMDB-MULTI & T1 & Unseen AUPR & 82.91$\pm$2.35 & -- & 80.97$\pm$1.85 & 78.25$\pm$2.15 & \underline{84.58$\pm$0.43} & -- & \textbf{87.20$\pm$0.75} \\
IMDB-MULTI & T2 & Unseen AUPR & 79.85$\pm$3.90 & -- & 82.90$\pm$1.16 & 79.89$\pm$1.05 & \underline{83.77$\pm$1.07} & -- & \textbf{85.39$\pm$0.82} \\
IMDB-MULTI & T3 & Unseen AUPR & 83.60$\pm$2.06 & -- & 80.87$\pm$1.57 & 82.04$\pm$2.05 & \underline{88.40$\pm$0.41} & -- & \textbf{90.20$\pm$1.13} \\
IMDB-MULTI & T4 & Unseen AUPR & 76.32$\pm$2.21 & -- & 81.62$\pm$1.20 & \underline{84.18$\pm$3.26} & 77.95$\pm$0.88 & -- & \textbf{84.50$\pm$0.75} \\
IMDB-MULTI & T5 & Unseen AUPR & 80.13$\pm$3.81 & -- & 83.36$\pm$1.89 & 80.43$\pm$0.92 & \underline{86.85$\pm$1.93} & -- & \textbf{89.97$\pm$0.56} \\
IMDB-MULTI & T6 & Unseen AUPR & 76.11$\pm$3.10 & -- & \underline{80.00$\pm$1.19} & 77.33$\pm$4.77 & 77.83$\pm$1.18 & -- & \textbf{82.14$\pm$2.04} \\
\bottomrule
\end{tabular}%
}
\end{table*}

\begin{table*}[!t]
\centering
\small
\caption{Dataset-level closed-set ablation of prototype attention pooling and dynamic prototype updating. Entries report mean $\pm$ population standard deviation of task-level mean scores; bold marks the highest mean for each dataset and metric.}
\label{tab:closed_set_ablation}
\tablelayout
\resizebox{0.7\textwidth}{!}{%
\begin{tabular}{lcccccc}
\toprule
\multirow{2}{*}{Dataset} & \multicolumn{3}{c}{AUROC (\%)} & \multicolumn{3}{c}{AUPR (\%)} \\
\cmidrule(lr){2-4}\cmidrule(lr){5-7}
 & OSGLAD- & Fixed-P & OSGLAD & OSGLAD- & Fixed-P & OSGLAD \\
\midrule
HSE & 74.54$\pm$0.60 & 76.50$\pm$1.54 & \textbf{78.98$\pm$1.58} & 61.64$\pm$34.34 & 63.50$\pm$34.57 & \textbf{64.69$\pm$33.93} \\
MMP & 86.57$\pm$1.35 & 88.85$\pm$1.26 & \textbf{91.13$\pm$1.10} & 75.86$\pm$19.79 & 78.48$\pm$19.17 & \textbf{80.34$\pm$17.99} \\
P53 & 81.79$\pm$0.98 & 82.86$\pm$1.42 & \textbf{85.97$\pm$1.02} & 61.99$\pm$34.52 & 63.05$\pm$35.43 & \textbf{65.76$\pm$33.30} \\
PPAR & 79.20$\pm$0.94 & 80.37$\pm$1.94 & \textbf{83.33$\pm$1.80} & 58.66$\pm$38.08 & 61.27$\pm$36.94 & \textbf{63.33$\pm$35.91} \\
AIDS & 96.57$\pm$0.07 & 98.60$\pm$0.07 & \textbf{99.56$\pm$0.07} & 96.80$\pm$0.09 & 98.42$\pm$0.49 & \textbf{99.39$\pm$0.50} \\
BZR & 84.25$\pm$0.96 & 86.42$\pm$0.77 & \textbf{89.64$\pm$0.25} & 78.95$\pm$14.99 & 83.38$\pm$11.89 & \textbf{85.17$\pm$12.06} \\
COX2 & 83.57$\pm$0.73 & 84.57$\pm$0.97 & \textbf{87.37$\pm$0.19} & 79.51$\pm$13.60 & 80.23$\pm$13.82 & \textbf{82.36$\pm$13.82} \\
DHFR & 85.17$\pm$0.03 & 85.87$\pm$0.66 & \textbf{89.01$\pm$0.12} & 84.57$\pm$3.47 & 85.70$\pm$4.62 & \textbf{87.97$\pm$3.66} \\
NCI1 & 83.93$\pm$1.75 & 86.33$\pm$1.56 & \textbf{88.57$\pm$1.13} & 82.12$\pm$1.58 & 85.21$\pm$0.75 & \textbf{87.03$\pm$0.78} \\
ENZYMES & 86.93$\pm$3.09 & 89.72$\pm$3.93 & \textbf{92.09$\pm$3.79} & 67.75$\pm$6.00 & 71.36$\pm$8.18 & \textbf{74.35$\pm$8.03} \\
hERG & 86.07$\pm$0.03 & 87.45$\pm$0.52 & \textbf{89.60$\pm$0.51} & 84.13$\pm$7.80 & 85.38$\pm$7.58 & \textbf{87.43$\pm$7.74} \\
IMDB-BINARY & 77.72$\pm$0.20 & 80.29$\pm$0.17 & \textbf{82.48$\pm$0.47} & 77.82$\pm$1.41 & 80.58$\pm$1.09 & \textbf{82.09$\pm$1.78} \\
\bottomrule
\end{tabular}%
}
\end{table*}

\clearpage
\twocolumn

\bibliographystyle{unsrt}
\bibliography{bib/refs}

\end{document}